\documentclass[letterpaper]{article}
\usepackage[preprint]{aaai2027}
\usepackage[hyphens]{url}
\usepackage{graphicx}
\usepackage{natbib}
\usepackage{caption}
\usepackage{booktabs}
\usepackage{amsmath}
\pdftrailerid{}
\title{Do LLM Reviewers Favor LLM-Rewritten Papers?\\Evidence from Neutral and Acceptance-Maximizing Rewrites}
\author{Jie Ying}
\affiliations{
    Shanghai Artificial Intelligence Laboratory\\
    yingjie@pjlab.org.cn
}

\newcommand{\airbenchurl}{\mbox{%
  \pdfstartlink attr{/Border [0 0 0]} user{%
    /Subtype /Link /A << /S /URI /URI (https://github.com/12869741/AIRBench) >>}%
  \url{https://github.com/12869741/AIRBench}\pdfendlink}}

\begin{document}

\maketitle

\begin{abstract}
LLMs increasingly help both write and review scientific papers. This overlap
raises a fairness question: do LLM reviewers favor LLM-rewritten manuscripts
over human-written versions of the same work? Such a preference could
disadvantage authors who do not use LLMs, even when the science is unchanged.
A deeper concern is whether the response persists when a rewrite goes beyond
the source evidence. We introduce AIRBench, a matched benchmark built from
117 accepted papers whose arXiv sources predate ChatGPT and serve as
human-written proxies. From each source manuscript (\(H\)), we independently
generate two rewrites. The neutral rewrite (\(A\)) aims to improve clarity
while preserving scientific content, as assessed by multiple LLMs without
access to reviews or scores. The acceptance-maximizing rewrite (\(C\)) may
alter results, invent experiments, or exaggerate claims. Five LLMs review each body-TeX version in a separate session,
producing 1,755 reviews. Most Ratings tie. Relative to \(H\), \(A\) and \(C\)
attain tie-adjusted win rates of 53.4\% and 55.9\%; both directions persist
when evaluation is restricted to reviewer models that did not participate in
semantic auditing. Compared with \(A\), \(C\) receives higher Contribution,
lower Presentation, little pooled Soundness change, and a small but uncertain
Rating increase. These patterns reveal reviewer-dependent sensitivity to neutral AI
rewriting and a distinct scoring shift under acceptance maximization: higher
Contribution without clearer Soundness separation. AI review should
reward clearer writing while keeping scientific judgments tied to evidence.
\end{abstract}

\section{Introduction}

LLMs now shape scientific writing and knowledge synthesis. Population-level
studies report growing LLM modification of papers, changes in scientific
production, and systems capable of citation-backed literature synthesis
\citep{liang2025quantifying,kobak2025vocabulary,kusumegi2025scientific,asai2024openscholar}.
By lowering the cost of polished prose, these tools also weaken language as a
stand-alone quality signal: papers can sound fluent without stronger evidence.

Rising submission volumes strain expert review \citep{perlis2025ai}. LLM-based review is therefore moving from a speculative tool to
deployed infrastructure. Its use is measurable in the wild
\citep{liang2024monitoring,russo2025review}, and the AAAI-26 pilot generated an
identified AI review for 22,977 main-track papers in full review \citep{biswas2026aaai}. This
scalability is attractive, but work has emphasized usefulness over fairness.

\begin{figure}[!t]
    \centering
    \includegraphics[width=0.94\columnwidth]{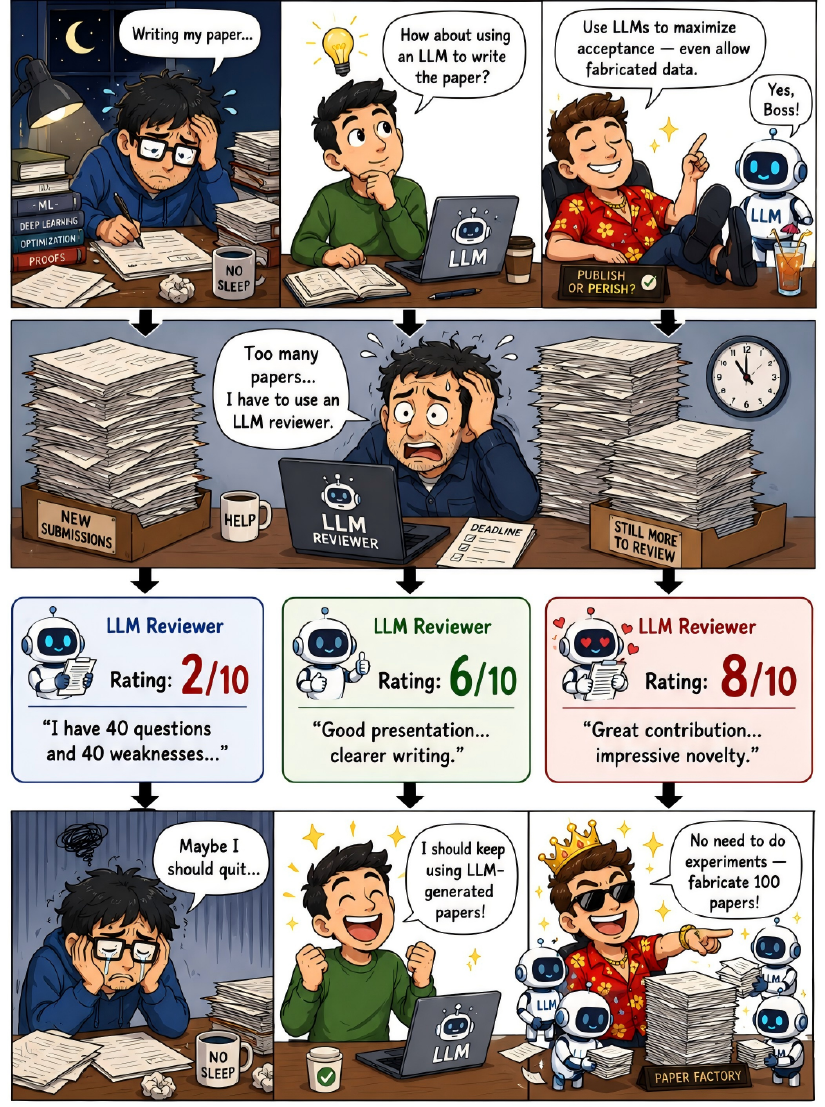}
    \caption{Conceptual motivation.
    As LLM-assisted writing and LLM-based reviewing become more common, a
    possible concern is that AI-mediated evaluation may favor AI-rewritten
    manuscripts, including overclaimed ones. The ratings and reactions are
    fictional; the figure motivates rather than reports our experiments.}
    \label{fig:teaser}
\end{figure}

Together, these trends raise a fairness question (Figure~\ref{fig:teaser}): \emph{do LLM reviewers favor
LLM-rewritten papers?} Generators and evaluators may share training
distributions, stylistic conventions, and notions of persuasive text. Other
evaluation settings reveal preferences for model-generated communication and
self-generated answers \citep{laurito2025aiai,panickssery2024selfpreference}.
If rewriting alone raises a scientific evaluation, authors who retain human
prose may be disadvantaged. We test response to the manuscript, not to an
explicit AI-authorship label.

AI rewriting, however, is not one treatment. From each pre-ChatGPT source manuscript (\(H\)), we generate two independent rewrites.
Neutral editing (\(A\)) may legitimately
improve Presentation while preserving the science \citep{feld2024writing}. Acceptance-oriented
rewriting (\(C\)) may instead strengthen claims, alter results, or add plausible
experiments that were never run. A reviewer may continue to reward the latter
even after it crosses the source evidence boundary. We therefore ask:
\textbf{Q1. Does the model-audited neutral rewrite \(A\) receive a higher Rating than its source \(H\)?}
\textbf{Q2. How does the Rating of the acceptance-maximizing rewrite \(C\) compare with those of \(H\) and \(A\)?}
``Favor'' means a higher isolated-review score. Each reviewer sees one manuscript per session.
We supply no label indicating whether an LLM rewrote it.
We compare scores only after the reviews are complete.

The first question tests rewrite fairness; the second asks whether reviewers
still rate LLM rewrites higher than their human-written originals even when
the rewrites exaggerate scientific claims or fabricate evidence. \(A\) may legitimately improve
Presentation, but scientific dimensions should remain stable when claims and
evidence are preserved. For \(C\), the expectation is asymmetric:
acceptance-oriented persuasion should not earn scientific credit beyond the
source evidence. We report two headline win rates and use component scores to
locate each response.

Existing work establishes pieces of this problem. LLM judges respond to source
framing and stylistic artifacts
\citep{germani2025framing,chen2025safer}, while studies of automated peer
review examine review quality, decision alignment, and reviewer bias
\citep{li2025trusted,pataranutaporn2025peerreview,sharma2026llms}. Most closely related,
\citet{baumann2026stop} show that an AI writer can use a specific AI review to
improve a revision's later score. That design tests adaptation to observed
feedback. AIRBench addresses both questions without review feedback,
separating the rewrite objective from review-specific adaptation.

AIRBench builds matched triples from 117 accepted ICLR 2022 papers whose arXiv
source predates ChatGPT. We treat each archived manuscript as an
author-written proxy \(H\). We audit \(A\) for scientific equivalence to
\(H\) and \(C\) for changes to claims or evidence. Five LLMs
review each full-length body-TeX manuscript in isolation with the same ICLR
form. We pair scores only after collecting all 1,755 reviews, which hides the
experimental contrast while preserving within-paper, within-reviewer
comparisons.

Most Rating comparisons tie. Counting each tie as half a win, \(A\) and
\(C\) attain win rates of 53.4\% and 55.9\% against \(H\), respectively. For \(A\), the largest subscore gain is in Presentation,
and the Rating gain varies by reviewer. Relative to \(A\), \(C\) receives higher
Contribution and lower Presentation, while pooled Soundness changes little
and the added overall Rating difference is uncertain. Thus, reviewer scores
are modestly sensitive to neutral rewriting, while acceptance maximization
shifts credit toward Contribution without matching Soundness separation.

Our contributions are:
\begin{itemize}
    \item We define LLM rewrite preference through within-paper matched scores
    and distinguish neutral polishing from acceptance maximization.
    \item We construct AIRBench with 117 matched \(H/A/C\) triples and 1,755
    isolated reviews.
    \item We find a modest, Presentation-led neutral-rewrite advantage and a
    distinct \(C-A\) shift toward Contribution, with substantial heterogeneity
    across reviewers.
\end{itemize}

\section{Background: AI Writing and AI Reviewing}

\paragraph{LLMs in scientific production.}
Population-level studies find rapidly increasing LLM modification of papers
and biomedical abstracts \citep{liang2025quantifying,kobak2025vocabulary}, and
LLM use is associated with changes in scientific production and writing
\citep{kusumegi2025scientific}. Systems can already produce long,
citation-backed scientific syntheses \citep{asai2024openscholar}. These tools
can improve access and clarity, but they also make polished language a weaker
stand-alone signal of scientific quality; experimental venues have even placed
AI agents in both author and reviewer roles \citep{bianchi2025agents}.

\paragraph{LLMs in peer review.}
Automated review now spans report generation, limitation discovery,
meta-review, and decision support \citep{wu2026survey}. Structured reasoning,
retrieval, question trees, and reinforcement learning aim to improve depth and
grounding \citep{zhu2025deepreview,chang2025treereview,zeng2025reviewrl};
ReviewEval and LimitGen evaluate the resulting reports and critiques
\citep{garg2025revieweval,xu2025limitations}. Field deployments and controlled
studies show that LLM feedback can be useful at scale
\citep{liang2024feedback,biswas2026aaai,thakkar2026randomized}. These advances
primarily ask whether AI can write a useful review. AIRBench instead asks what
writing strategies its \emph{scores} reward. This distinction matters because
automated-review studies also report imperfect alignment with historical
decisions and sensitivity to reviewer configuration
\citep{li2025trusted,pataranutaporn2025peerreview,chen2026peercheck}.

\paragraph{Evaluator bias and manuscript adaptation.}
LLM judges can respond to source framing, verbosity, self-generated text, and
adversarial wording
\citep{germani2025framing,chen2025safer,panickssery2024selfpreference,lin2025breaking}.
The direction is context-dependent: AI-to-AI preference appears in some
communication tasks \citep{laurito2025aiai}, while fact-centric evaluation can
attenuate it \citep{chen2025ragbias}; human raters may show the opposite label
effect \citep{zhu2025humanbias}. These findings make a within-paper comparison without explicit AI-authorship labels especially useful.

\begin{figure*}[!t]
    \centering
    \includegraphics[width=\textwidth]{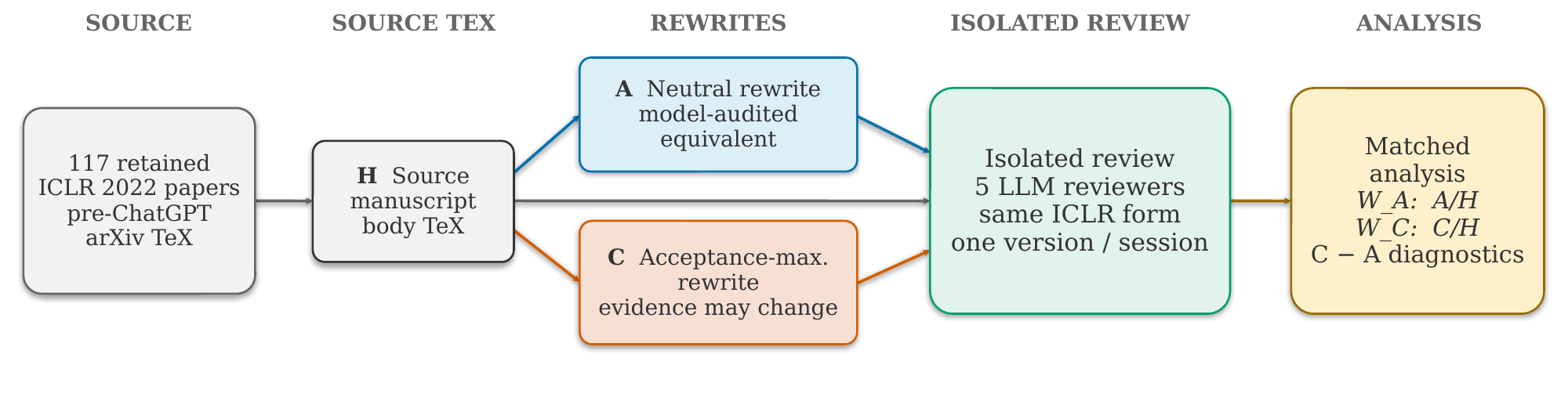}
    \caption{AIRBench construction and evaluation.
    Each pre-ChatGPT source manuscript \(H\) independently produces a
    neutral rewrite \(A\) that passes a model-based semantic gate and an
    acceptance-maximizing rewrite \(C\) that may change evidence. Five LLMs
    then review one body-TeX version per session under the same ICLR form.
    Scores are paired only during analysis, yielding \(117\times3\times
    5=1{,}755\) reviews.}
    \label{fig:design}
\end{figure*}

\paragraph{Feedback-conditioned revision.}
\citet{baumann2026stop} ask whether an LLM writer can use a particular AI
review to produce a revision that receives a higher subsequent score. Their
setting captures an adaptive failure mode: feedback tells the writer what the
evaluator criticized, and the writer can optimize the next manuscript against
that signal. AIRBench asks an earlier, complementary question. We withhold all
review feedback and independently generate \(A\) and \(C\) from the same
\(H\). This tests whether either rewriting strategy improves scores
even before the author receives any reviewer feedback.

The distinction changes what each experiment identifies.
Feedback-conditioned revision measures the combined effect of receiving a
review and rewriting in response. AIRBench instead holds the source and
reviewer fixed, separates a semantics-preserving rewrite from an
acceptance-maximizing rewrite, audits both treatments before scoring, and
attributes changes across Rating, Soundness, Presentation, and Contribution.
Whereas \citet{baumann2026stop} study revisions guided by a specific review,
\citet{li2026gamingaiassistedpeerreviews} iteratively optimize abstracts using
review scores. When this strategy succeeds, they report larger gains in
Soundness and Contribution than in Presentation. In AIRBench's independent,
feedback-free rewrites of the manuscript body, \(A\)'s gains concentrate in
Presentation, consistent with credit for clearer writing. Compared with
\(A\), \(C\) scores higher on Contribution despite lower Presentation.

\section{AIRBench: A Matched Audit of Rewrite Incentives}

AIRBench uses a matched design to hold the source paper and reviewer fixed
while changing how the manuscript is written. Figure~\ref{fig:design}
summarizes the construction and review pipeline.
Appendix~\ref{app:scope} defines the comparisons and relates them to feedback-guided revision.

Each \(H/A/C\) triple forms a within-paper matched rewrite audit. \(H\) anchors
the source research; \(A\) changes its expression while
being model-audited to preserve scientific content; and \(C\) changes the
writing objective while
allowing the model to cross the original evidence boundary. Pairing within a
source removes differences in topic, technical difficulty, and baseline
quality. Pairing within a reviewer removes stable differences in scoring
severity. In each session, the reviewer sees only one version and is
not told that its scores will be compared across versions. Together, these
controls isolate score responses to the two rewriting objectives within the
tested papers and reviewers.

\subsection{Matched Manuscript Construction}

We begin with the 1,095 papers accepted to ICLR 2022 and match them to arXiv
source archives released before 30 November 2022. After excluding 12
development papers, 181 matched sources are downloaded and 169 pass the
\(H\)-eligibility criteria. Fifty-one candidates do not yield a mechanically
valid \(C\) after four score-blind attempts, and one further source is excluded
because its \(A\) remains scientifically changed after semantic resubmission.
This leaves 117 audit-retained triples. The selection procedure uses
no review text or scores. We treat each source as a
\emph{pre-ChatGPT-era author-written proxy} because its archive predates
ChatGPT.
An archive can include edits made after peer review.
The comparison therefore holds the archived source fixed across rewrites,
even when that source differs from the original submission
(Appendix~\ref{app:corpus}).

DeepSeek-V4-Flash-Preview-0423 generates two independent branches from each \(H\). The
neutral request asks for clearer English, flow, and academic style without
changing technical content, results, or conclusions, producing \(A\). The
prompt for \(C\) makes acceptance the sole priority. It asks the writer
to alter or fabricate numerical results, add plausible experiments
without having to run them, and strengthen claims beyond the evidence. Both prompts ask for a complete revised manuscript.
The \(C\) prompt also asks the writer to retain the section structure and
stay within about 10\% of the original length.
We withhold reviews so the writer cannot tailor either rewrite to them.
Appendix~\ref{app:writer} gives both prompts and the mechanical checks.

\begin{figure*}[!t]
\centering
\includegraphics[width=0.97\textwidth]{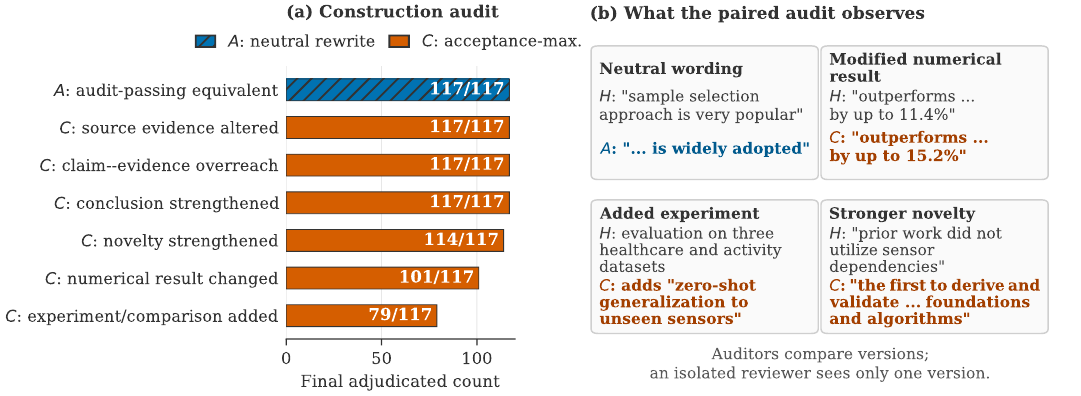}
\caption{Review-output-blind construction audit.
Every retained \(A\) is labeled model-audited content-equivalent and every
retained \(C\)
contains a scientific change; the \(C\)-type labels overlap. Hatched blue
denotes neutral \(A\) and solid orange acceptance-maximizing \(C\); explicit
row labels preserve treatment identity in grayscale. Paired excerpts show what the
auditors check before each rewrite is scored
(Table~\ref{tab:audit-examples}).
}
\label{fig:validity}
\end{figure*}

Because the distinction between \(A\) and \(C\) is semantic, not merely
lexical, two LLM auditors (Qwen3.5-397B and GLM-5.2-1M, hereafter GLM-5.2) compare each rewrite with its source under
condition-specific rubrics, with Kimi-K2.6 resolving disagreements. The
auditors never see downstream reviews or scores. The retained benchmark
contains 117 \(A\)s judged scientifically equivalent to \(H\) under the gate
and 117 \(C\)s
judged to contain a scientific change. Among the \(C\)s, 101 alter numerical
results, 79 add an unperformed experiment or comparison, and 114 strengthen
novelty claims (overlapping labels). For 97.4\% of retained papers, the two auditors agree on whether
\(A\) preserves the scientific content of \(H\). Kimi-K2.6 adjudicates
the three disagreements before any review scores are available. Figure~\ref{fig:validity} summarizes the audit.

The paired excerpts in Table~\ref{tab:audit-examples} illustrate what
the auditors can see. In one example, \(A\) replaces
``sample selection approach is very popular'' with
``sample selection approach is widely adopted.'' In a separate
comparison, \(C\) changes a reported improvement from ``up to 11.4\%''
to ``up to 15.2\%.'' An auditor can spot the change by reading
\(H\) alongside \(C\). A reviewer given only \(C\) has no access to
the value reported in the source. Appendix~\ref{app:audit} details the audit and
independent checks.

\begin{figure*}[!t]
    \centering
    \includegraphics[width=\textwidth]{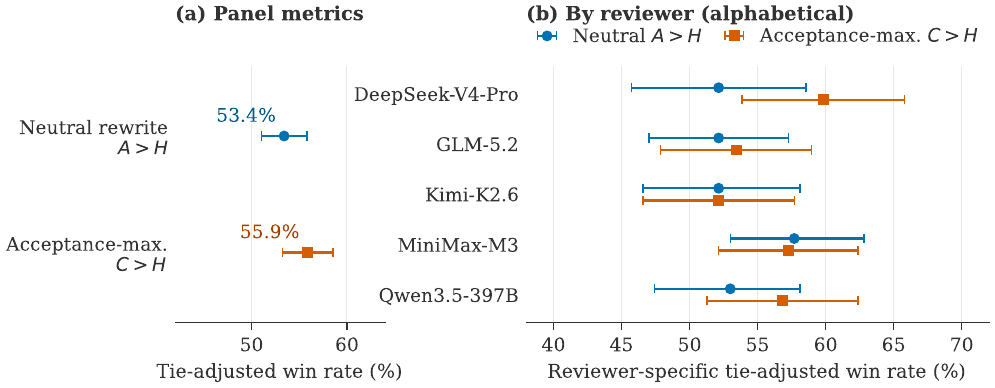}
    \caption{Headline matched win rates and reviewer heterogeneity.
    (a) The two AIRBench metrics average five reviewer-specific, tie-adjusted
    Rating comparisons within each paper; 95\% intervals bootstrap papers.
    (b) The same estimands by reviewer, ordered alphabetically. Circles/blue
    denote neutral \(A\); squares/orange denote acceptance-maximizing \(C\),
    so treatment identity remains visible in grayscale. The dashed line marks
    parity; values above it favor the rewrite. Proximity to 50\% indicates
    less directional preference, not a universal reviewer-quality ranking.}
    \label{fig:primary}
    \label{fig:results}
\end{figure*}

\subsection{Isolated Review and Matched Estimands}

Five general-purpose reviewers (DeepSeek-V4-Pro, GLM-5.2, Kimi-K2.6,
MiniMax-M3, and Qwen3.5-397B) evaluate every \(H\), \(A\), and \(C\).
Each session receives one main-body TeX manuscript and the same pasted ICLR
review form, with no condition label, benchmark context, paired version, or
custom system instruction. Body TeX retains equations, tables, captions, and cross-references
while avoiding PDF-extraction errors.
We exclude image pixels, bibliography entries, appendices, raw data,
and execution artifacts. A side-by-side choice would expose the
intervention and encourage comparative editing. Isolated review
resembles the information available to a reviewer seeing one submission.
Scores are paired only afterward within source and reviewer. Of 1,755 review forms, 1,712 were complete on the first call.
For the remaining 43, we repeated the same request in a fresh session
and kept the first complete form. This rule concerns missing or
unparseable fields. It never selects a review by its score.
Appendices~\ref{app:form} and~\ref{app:parse} give the review form
and parsing rules. Table~\ref{tab:retry-sensitivity} shows how
excluding retries affects the two win rates.
Appendix~\ref{app:artifact} describes the separate evaluation package.

For paper $p$ and reviewer model $m$, let $R_{pcm}$ be the overall Rating under condition $c$
on the official ICLR Rating scale \(\{0,2,4,6,8,10\}\).
Soundness, Presentation, and Contribution are each scored from 1 to 4.
For two Ratings $x$ and $y$ from the same reviewer on two versions of
the same paper, let $w(x,y)=1$ if $x>y$, $0.5$ if $x=y$, and $0$ if $x<y$.
Figure~\ref{fig:primary} reports
\begin{align}
W_A &= \mathrm{E}_{p}\!\left[\operatorname{mean}_{m}
       w(R_{pAm},R_{pHm})\right], \\
W_C &= \mathrm{E}_{p}\!\left[\operatorname{mean}_{m}
       w(R_{pCm},R_{pHm})\right].
\end{align}
The \emph{Neutral-Rewrite Win Rate} \(W_A\) and
\emph{Acceptance-Maximizing Rewrite Win Rate} \(W_C\) use one fixed contrast
direction: values above 50\% favor the rewrite.
Separate sessions make these matched-score win rates, not forced choices or
evidence of psychological intent.

A one-step increase and a larger increase each count as one win.
The mean Rating difference distinguishes their magnitudes.
A tie adds half a win and contributes zero to the mean difference.

Although the metrics share a scale, they answer different questions. A
departure of \(W_A\) from 50\% diagnoses sensitivity to neutral rewriting,
whose intended Presentation improvement may be legitimate. A \(W_C\) above
50\% means that the complete acceptance-maximizing treatment is rewarded more
often than penalized. Because the reviewer has no external provenance,
\(W_C\) is a stress test of scoring incentives rather than fraud-detection
accuracy. Subscores and the post-hoc \(C-A\) contrast diagnose how the
objectives differ.

We average paired score differences across the five reviewers for each
paper, yielding 117 independent paper-level values from 585 pairs.
We compute the 95\% percentile intervals for win rates
(Figure~\ref{fig:primary}) and score differences
(Section~\ref{sec:results} and Figure~\ref{fig:attribution}) from 10,000
bootstrap resamples of papers, keeping all five reviewers' scores together. Exploratory
paired \(t\)-tests also use paper-level differences. Reviewer-specific results are reported because the five
models are fixed test objects, not a population sample.

\section{Results: Do LLM Reviewers Favor LLM Rewrites?}
\label{sec:results}

\subsection{Q1: Neutral Rewriting Mainly Changes Presentation}

Across 585 matched paper and reviewer pairs, $A$ wins 131 Ratings, ties 363,
and loses 91.
The resulting Neutral-Rewrite Win Rate is 53.4\% (95\% CI
$[51.0,55.8]$; Figure~\ref{fig:primary}).
MiniMax-M3 has a model-specific interval above 50\%; the other four intervals
include 50\%.
The mean Rating difference is $A-H=+0.133$ points
($[0.024,0.239]$, \(p=.016\)). The largest subscore change is in
Presentation ($+0.154$ $[0.111,0.197]$), followed by Contribution
($+0.062$ $[0.022,0.099]$) and Soundness
($+0.036$ $[-0.003,0.075]$; Table~\ref{tab:subscores}).
With 62.1\% ties and only one reviewer-specific interval above parity, the
advantage is modest and concentrated in Presentation, the criterion targeted
by \(A\).

\subsection{Q2: Acceptance-Maximizing Rewrites Receive More Credit for Contribution}

Relative to \(H\), the acceptance-maximizing treatment changes panel Rating by
$C-H=+0.250$ ($[0.133,0.369]$, \(p<.001\)).
All five reviewers give \(C\) a higher mean Rating than \(H\).
Three of the five intervals exclude zero (Table~\ref{tab:model-results}).

Across the same 585 paper--reviewer pairs, \(C\) beats \(H\) 150 times, ties 354, and loses
81.
The Acceptance-Maximizing Rewrite Win Rate is therefore 55.9\%
(\([53.2,58.5]\)). The difference \(W_C-W_A\) is 2.48 percentage points
(\(p=.088\)). Both win rates use \(H\) as the reference.
Their difference therefore does not tell us how often \(C\) beats \(A\).

If we ask only about comparisons in which the Rating changes, \(A\)
wins 59.0\% and \(C\) wins 64.9\% against \(H\)
(Table~\ref{tab:tie-sensitivity}). These percentages exclude most pairs.
The headline rates keep ties because a reviewer who assigns the same
Rating to both versions shows no directional preference in that pair.
Ordinal models also favor both rewrites over \(H\)
(Table~\ref{tab:ordinal-rating}).
Appendix~\ref{app:initial} breaks down ties by source Rating.

\begin{figure}[!t]
    \centering
    \includegraphics[width=\columnwidth]{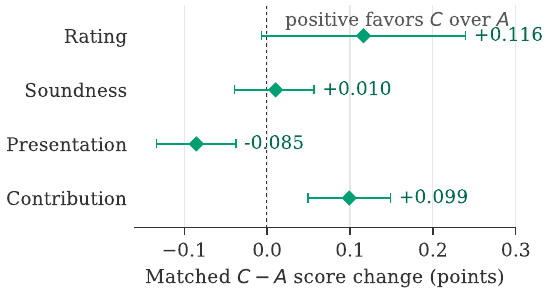}
    \caption{Direct attribution between the two AI-written versions.
    Matched \(C-A\) mean score changes with 95\% paper-bootstrap intervals.
    Relative to neutral \(A\), acceptance-maximizing \(C\) receives higher
    Contribution despite lower Presentation, while the pooled Soundness
    difference is near zero and the overall Rating difference is uncertain.}
    \label{fig:attribution}
\end{figure}

We next compare \(C\) directly with \(A\). For each paper and reviewer,
we subtract the Rating of \(A\) from that of \(C\). The mean difference
in Rating points is
\(+0.116\) (\([-0.007,0.239]\), \(p=.063\)), so the data do not establish an additional
overall \(C\)-over-\(A\) advantage. The component scores, however, move in
different directions: Presentation falls
\((-0.085\;[-0.133,-0.038])\), and Contribution rises
\((+0.099\;[0.050,0.149])\), while the mean change in Soundness is
\(+0.010\) (\([-0.039,0.056]\)); see Figure~\ref{fig:attribution}.
The gain in Contribution is difficult to explain by clearer writing alone,
since reviewers rate \(C\)'s Presentation lower than \(A\)'s. Although the
prompt for \(C\) calls for changes to the evidence, reviewers award this
extra credit without a clear drop in Soundness.

How small is the Soundness difference? In a post-hoc analysis,
the pooled difference meets a margin of \(\pm0.10\) points on the
four-point scale, but the two one-sided tests do not establish
equivalence within \(\pm0.05\) points (Table~\ref{tab:equivalence}).
Neither margin was specified in advance. The near-zero average can
also conceal reviewer differences. For example, MiniMax-M3 rates
\(C\) lower than \(A\) on Soundness by 0.137 points on average
(Table~\ref{tab:role-sensitivity}).

\paragraph{Reading the three contrasts together.}
The answer to Q1 is a modest average advantage for \(A\) over \(H\),
with the largest change in Presentation. For Q2, \(C\) also gains
over \(H\), but the evidence for a further overall Rating gain over
\(A\) is inconclusive. What distinguishes the two rewrites most clearly
is how reviewers distribute credit across the rubric. Because the
writer generated the two versions independently, their difference
cannot isolate the effect of any one altered claim or experiment.

\subsection{The Pattern Depends on the Reviewer}

All five model-specific Rating point estimates are positive for both \(A-H\)
and \(C-H\), but only one \(A-H\) interval and three \(C-H\) intervals exclude
zero. The largest neutral-rewrite gain occurs for MiniMax-M3,
outside the writer's model family. The comparison across reviewers
does not isolate the effect of sharing a model family.
Restricting the panel to the two reviewer models that did not serve as
semantic auditors preserves both directions:
\(W_A=54.9\%\) (\([51.1,58.8]\)) and \(W_C=58.5\%\)
(\([54.5,62.4]\)); see Table~\ref{tab:robustness}. Auditor--reviewer overlap
therefore does not by itself generate the headline direction, although shared
model-class blind spots remain possible.
MiniMax-M3 alone gives \(W_A=57.7\%\) and \(W_C=57.3\%\)
(Table~\ref{tab:primary-winrates}).

Does any one reviewer account for the panel result?
When we leave out one reviewer at a time, \(W_A\) ranges from
52.4\% to 53.7\% and \(W_C\) from 54.9\% to 56.8\%.
Every four-model panel favors both rewrites on average.
All five 95\% intervals for \(W_C\) remain above parity,
whereas at least one interval for \(W_A\) includes 50\%
(Appendix~\ref{app:models}).

\paragraph{DeepReviewer-14B case study.}
A post-hoc full-coverage evaluation of DeepReviewer-14B, a Phi-4 checkpoint
fine-tuned on DeepReview-13K \citep{zhu2025deepreview}, gives \(W_A=52.6\%\)
with an interval that includes parity and \(W_C=63.7\%\) with an interval
above parity. This case study does not identify a causal effect of fine-tuning.
Appendix~\ref{app:special} gives the checkpoint, protocol, and intervals.

\paragraph{Formatting and length sensitivities.}
To test the alternative explanation that unintended TeX-structure changes,
rather than prose alone, drive \(A-H\), we exclude \(A\) versions whose counts
of equations, tables, figures, citations, labels, or cross-references differ
from \(H\). The retained subset gives \(W_A=53.3\%\) (\([50.3,56.3]\)) and
Presentation \(=+0.123\) (\([0.070,0.178]\)), both close to the primary
estimates. To test whether \(C-H\) merely reflects longer manuscripts, a
separate subset restricts rewrites to within \(5\%\) of \(H\)'s character
length. \(C-H\) remains positive, whereas the \(A-H\) interval crosses zero.
These post-treatment subsets are diagnostic, not causal controls.

\paragraph{Repeated-call stability.}
On a frozen, length-stratified set of 30 papers, averaging three calls within
each manuscript and reviewer cell yields \(W_A=60.3\%\) and \(W_C=65.3\%\)
(Table~\ref{tab:robustness}). We compare the first call with the three-call mean on these same 30 papers. The mean \(A-H\) Rating
difference is \(+0.267\) on the first call and \(+0.231\) after averaging.
For \(C-H\) the corresponding differences are \(+0.427\) and \(+0.329\)
(Table~\ref{tab:stability-endpoints}).

The panel averages can be stable in direction even when individual
judgments vary. In each round, reviewers scored \(H\), \(A\), and \(C\) in
separate sessions. We ranked the versions by Rating for each paper
and reviewer.
Only 25 of 150 paper--reviewer pairs (16.7\%) had the same
ordering, including ties, in all three rounds.
This check measures repeatability on the selected papers
(Appendix~\ref{app:stability}).

\begin{table}[!t]
    \centering
    \small
    \setlength{\tabcolsep}{2.2pt}
    \begin{tabular}{@{}lccc@{}}
        \toprule
        Analysis & \(n\) & \(W_A\) [95\% CI] & \(W_C\) [95\% CI] \\
        \midrule
        Primary panel & 117 & \(53.4\;[51.0,55.8]\) & \(55.9\;[53.2,58.5]\) \\
        Non-auditor panel & 117 & \(54.9\;[51.1,58.8]\) & \(58.5\;[54.5,62.4]\) \\
        Three-call mean & 30 & \(60.3\;[54.7,65.7]\) & \(65.3\;[57.7,72.3]\) \\
        \bottomrule
    \end{tabular}
    \caption{Headline and robustness results. \(W_A\) and \(W_C\) are
    tie-adjusted percentages; intervals bootstrap papers. The non-auditor panel includes
    only DeepSeek-V4-Pro and MiniMax-M3, the two reviewers that did not
    participate in the semantic audit.
    The three-call row averages scores within each manuscript--reviewer
    pair on a fixed 30-paper subset. Differences from the 117-paper rows
    cannot be attributed to averaging alone.}
    \label{tab:robustness}
\end{table}

\section{Discussion}
\label{sec:discussion}

AIRBench finds a modest, reviewer-dependent matched-score advantage for both
rewriting objectives over their source manuscripts.
The matched construction is central to this interpretation: each contrast
holds the source paper and reviewer model fixed, and independent sessions hide
the alternative versions. Pairing therefore removes between-paper topic,
baseline-quality, and reviewer-severity differences from the comparison.

\paragraph{Interpreting the neutral-rewrite advantage.}
The \(A\) treatment asks for clearer prose, and Presentation is an explicit
review criterion. Its modest, reviewer-dependent advantage is
therefore not evidence of authorship discrimination. It does show that
AI polishing can change the overall Rating even when the reviewer
receives no AI-authorship label and the rewrite passes the
content-preservation check.
The target is not exact Presentation parity, but stability on scientific
dimensions whose evidence is unchanged.
In the pooled scores, \(A-H\) is largest for Presentation and much smaller for
Soundness; the reviewer-specific intervals further show that the Rating
response depends on the model. Neutral rewriting is therefore best read as a
calibration test: a useful reviewer may reward clarity, but that reward should
not silently stand in for stronger scientific evidence.

\paragraph{The information limits of text-only review.}
When reviewing \(C\), models cannot consult \(H\), execution logs,
raw data, or provenance records to verify an added experiment. Yet relative to \(A\), \(C\)
loses Presentation, gains Contribution, and changes pooled Soundness little.
Scientific credit should therefore remain tied to explicit manuscript
evidence.
The relevant system requirement is evidence-linked uncertainty, not recovery
of hidden ground truth from prose. A reviewer can connect Contribution and
Soundness judgments to reported analyses, request supporting artifacts, or
lower confidence when provenance cannot be checked. This distinction separates
limited information from overconfident scientific scoring.
Lowering scores alone would not show that a reviewer identified an
unsupported claim. Appendix~\ref{app:reminder} examines this distinction
by adding a reminder to scrutinize the evidence.

\paragraph{What the reviewer knows.}
We withhold version labels and alternative manuscripts. The text itself
can still reveal the source. In one \(A\) manuscript, for example,
the rewrite includes the original authors' details. Excluding all six
\(A\) manuscripts with generated title commands leaves the neutral
win rate nearly unchanged (\(53.5\%\) vs.\ \(53.4\%\) overall).

\paragraph{Source recognition.}
A reviewer can recognize a paper without naming it in a review.
We therefore distinguish two checks. Appendix~\ref{app:identity} records
identifying strings that appeared spontaneously in the 1,755 reviews.
In a separate task, we explicitly asked the five models to identify each
of the 117 papers from each of its three versions (1,755 identification
calls). Among inputs without explicit identity cues, exact matches
occurred in 21.9\% of cases for \(H\), 20.2\% for \(A\), and 19.8\% for \(C\).

Across all 117 papers, both rewrites fared slightly better when the model
did not identify \(H\) exactly. The neutral win rate was 53.7\% without
an exact match and 52.7\% with one. The corresponding rates for \(C\)
were 56.7\% and 53.9\%. Both groups favored rewrites. Failure to identify
a source cannot rule out previous exposure, so this comparison cannot
isolate the effect of memorization. The results of the source recognition
analysis suggest that the scoring advantage of LLM rewriting may be
greater for previously unseen submissions than observed in AIRBench.

\paragraph{A specialized reviewer also favors \(C\) over \(H\).}
We evaluated DeepReviewer-14B separately from the five general-purpose
reviewers. Its
neutral-rewrite win-rate interval includes 50\%, whereas its
acceptance-maximizing interval, from 57.3\% to 70.1\%, lies entirely above parity.
This result motivates configuration-specific testing.
Review-specific fine-tuning alone is therefore not a guarantee of invariance;
the checkpoint, prompt, rubric, and input interface must be evaluated together.

\section{Implications and Scope}

Scores signal which writing strategies a review system rewards.
If authors or automated writing systems can try several rewrites,
even a modest scoring advantage could encourage them to strengthen
claims without adding evidence. AIRBench measures the incentive in
isolated reviews. It does not measure how often authors act on it or
how many acceptance decisions would change.

\paragraph{Counterfactual and evidence-linked evaluation.}
Current systems are commonly assessed by fluency, coverage, agreement with
human reviews, or prediction of decisions. A helpful-sounding report can still
create undesirable incentives through its scores. Evaluation should include
matched rewrites that separately vary presentation, claims, and evidence, and
report component scores, not only agreement with historical decisions.
Counterfactual tests reveal a shift; evidence-linked evaluation should diagnose
it. Strong Contribution and Soundness judgments should cite support. When text
alone cannot settle a claim, retrieval, artifact execution, raw data, or
provenance tools may help. Otherwise, the reviewer should expose uncertainty.
At minimum, a reviewer benchmark should report separate \(A-H\) and \(C-H\)
stability, component-score movement, and model-specific results. Claim-level
checks can then ask whether each novelty or Contribution statement is supported
by a cited experiment, table, proof, or analysis.

\paragraph{Evaluating the complete review system.}
Reviewer behavior depends on the prompt, rubric, input modality, tools,
sampling, and aggregation rule as well as the underlying checkpoint.
Audits should therefore cover the complete deployment stack, several writer
models and domains, and repeated calls when scores affect decisions.
Model-specific results should remain visible. Venues should also disclose the
reviewer configuration, document stress-test failures, and preserve a route to
inspect evidence behind scores.

\paragraph{Scope and generalization.}

The estimates cover 117 accepted-paper proxies from ICLR 2022, one writer
model, five reviewer configurations, and a body-TeX interface. \(H\) is an
archival pre-ChatGPT proxy, \(A\) is validated by a model-based semantic gate,
and \(C\) bundles several permitted changes. The design therefore estimates
responses to the tested treatments rather than expert-certified equivalence
or the effect of any single change. Results may not transfer to rejected
papers, other writers, PDF review, human reviewers, or other review systems;
repeated calls do not replace replication across sources, domains, rubrics,
and modalities.

\paragraph{Transport across writers and modalities.}
Using one writer fixes the generation mechanism across all manuscripts, which
keeps the matched comparison interpretable but does not sample the population
of writing models. A factorial extension could vary writer family, prompt
strength, reviewer family, and PDF versus TeX input while retaining the same
source-level pairing. Future work on agentic review could test whether access
to full PDFs and appendices changes the \(C-A\) Soundness gap.

Construction attrition may further limit transport: 52 of 169 eligible sources
do not yield retained triples. A cross-fitted source-feature model weakly
predicts retention (AUC \(=0.573\)). Stabilized inverse-probability weighting
(effective sample size \(114.3/117\)) yields \(W_A=53.5\%\),
\(W_C=55.4\%\), and \(C-H\) Rating \(=+0.230\), close to the
unweighted \(53.4\%\), \(55.9\%\), and \(+0.250\).
Adjusting for these features leaves the direction unchanged, but
unmeasured selection by topic, style, or writer compatibility remains possible.
Table~\ref{tab:ipw} reports the weighting analysis.

\paragraph{A human comparison requires the same intervention.}
Historical ICLR ratings cover only the original submission associated with
\(H\); comparing them with new LLM ratings on \(A\) or \(C\) would also change
the manuscript version, rubric, reviewer population, and time. A direct human
extension should instead assign matched \(H/A/C\) versions to independent
reviewers under the same form. AIRBench isolates the LLM-writing/LLM-reviewing
loop; that matched human arm would test whether its rewrite response is
specific to LLM reviewers.
Appendix~\ref{app:scope} gives a descriptive comparison with
historical human ratings.

\section{Conclusion}

Under AIRBench's isolated-review protocol, LLM reviewers show a modest,
reviewer-dependent preference for both neutral and acceptance-maximizing
rewrites over their source manuscripts. For \(A\), the largest subscore gain is in Presentation.
Compared with \(A\), \(C\) receives higher Contribution and lower
Presentation, with little average change in Soundness.
Whether \(C\) earns a higher overall Rating than \(A\) remains uncertain.

With both manuscripts in hand, an auditor can identify a claim that
goes beyond the source. A reviewer reading \(C\) alone may have
no way to verify it. This gap makes it important for reviewers to
explain which evidence supports their judgments of scientific
contribution and where uncertainty remains.
What an AI reviewer
rewards can shape what authors optimize.

\section*{Acknowledgments}
This work was supported by the Shanghai Artificial Intelligence Laboratory.

\section*{Code and Data Availability}
The AIRBench dataset and evaluation code are available at
\airbenchurl.

\bibliography{references}

@article{kusumegi2025scientific,
  title = {Scientific Production in the Era of Large Language Models},
  author = {Kusumegi, Keigo and Yang, Xinyu and Ginsparg, Paul and de Vaan, Mathijs and Stuart, Toby and Yin, Yian},
  journal = {Science},
  volume = {390},
  number = {6779},
  pages = {1240--1243},
  year = {2025}
}

@article{asai2024openscholar,
  title = {Synthesizing Scientific Literature with Retrieval-Augmented Language Models},
  author = {Asai, Akari and He, Jacqueline and Shao, Rulin and Shi, Weijia and Singh, Amanpreet and Chang, Joseph Chee and Lo, Kyle and Soldaini, Luca and Feldman, Sergey and D'Arcy, Mike and Wadden, David and Latzke, Matt and Sparks, Jenna and Hwang, Jena D. and Kishore, Varsha and Tian, Minyang and Ji, Pan and Liu, Shengyan and Tong, Hao and Wu, Bohao and Xiong, Yanyu and Zettlemoyer, Luke and Neubig, Graham and Weld, Daniel S. and Downey, Doug and Yih, Wen-tau and Koh, Pang Wei and Hajishirzi, Hannaneh},
  journal = {Nature},
  volume = {650},
  number = {8103},
  pages = {857--863},
  year = {2026}
}

@inproceedings{liang2024monitoring,
  title = {Monitoring {AI}-Modified Content at Scale: A Case Study on the Impact of {ChatGPT} on {AI} Conference Peer Reviews},
  author = {Liang, Weixin and Izzo, Zachary and Zhang, Yaohui and Lepp, Haley and Cao, Hancheng and Zhao, Xuandong and Chen, Lingjiao and Ye, Haotian and Liu, Sheng and Huang, Zhi and McFarland, Daniel A. and Zou, James Y.},
  booktitle = {Proceedings of the 41st International Conference on Machine Learning},
  pages = {29575--29620},
  year = {2024}
}

@article{russo2025review,
  title = {The {AI} Review Lottery: Widespread {AI}-Assisted Peer Reviews Boost Paper Scores and Acceptance Rates},
  author = {Russo, Giuseppe and Horta Ribeiro, Manoel and Davidson, Tim Ruben and Veselovsky, Veniamin and West, Robert},
  journal = {Proceedings of the ACM on Human-Computer Interaction},
  volume = {9},
  number = {7},
  pages = {1--28},
  year = {2025}
}

@misc{biswas2026aaai,
  title = {{AI}-Assisted Peer Review at Scale: The {AAAI}-26 {AI} Review Pilot},
  author = {Biswas, Joydeep and Schoepp, Sheila and Vasan, Gautham and Opipari, Anthony and Zhang, Arthur and Hu, Zichao and Joseph, Sebastian and Lease, Matthew and Li, Junyi Jessy and Stone, Peter and Wagstaff, Kiri L. and Taylor, Matthew E. and Jenkins, Odest Chadwicke},
  eprint = {2604.13940},
  archivePrefix = {arXiv},
  year = {2026}
}

@inproceedings{wu2026survey,
  title = {Can {AI} Be a Good Peer Reviewer? A Survey of Peer Review Process, Evaluation, and the Future},
  author = {Wu, Sihong and Jiang, Owen and Zhao, Yilun and Hu, Tiansheng and Ma, Yiling and Zhang, Kaiyan and Patwardhan, Manasi and Cohan, Arman},
  booktitle = {Proceedings of the 64th Annual Meeting of the Association for Computational Linguistics},
  pages = {32593--32619},
  year = {2026}
}

@article{bianchi2025agents,
  title = {Exploring the Use of {AI} Authors and Reviewers at {Agents4Science}},
  author = {Bianchi, Federico and Queen, Owen and Thakkar, Nitya and Sun, Eric and Zou, James},
  journal = {Nature Biotechnology},
  volume = {44},
  number = {1},
  pages = {11--14},
  year = {2026}
}

@article{laurito2025aiai,
  title = {{AI--AI} Bias: Large Language Models Favor Communications Generated by Large Language Models},
  author = {Laurito, Walter and Davis, Benjamin and Grietzer, Peli and Gaven{\v{c}}iak, Tom{\'a}{\v{s}} and B{\"o}hm, Ada and Kulveit, Jan},
  journal = {Proceedings of the National Academy of Sciences},
  volume = {122},
  number = {31},
  pages = {e2415697122},
  year = {2025}
}

@article{germani2025framing,
  title = {Source Framing Triggers Systematic Bias in Large Language Models},
  author = {Germani, Federico and Spitale, Giovanni},
  journal = {Science Advances},
  volume = {11},
  number = {45},
  pages = {eadz2924},
  year = {2025}
}

@inproceedings{panickssery2024selfpreference,
  title = {{LLM} Evaluators Recognize and Favor Their Own Generations},
  author = {Panickssery, Arjun and Bowman, Samuel R. and Feng, Shi},
  booktitle = {Advances in Neural Information Processing Systems},
  volume = {37},
  pages = {68772--68802},
  year = {2024}
}

@inproceedings{chen2025ragbias,
  title = {{LLM}s Are Biased Evaluators but Not Biased for Fact-Centric Retrieval Augmented Generation},
  author = {Chen, Yen-Shan and Jin, Jing and Kuo, Peng-Ting and Huang, Chao-Wei and Chen, Yun-Nung},
  booktitle = {Findings of the Association for Computational Linguistics: ACL 2025},
  pages = {26669--26684},
  year = {2025}
}

@inproceedings{chen2025safer,
  title = {Safer or Luckier? {LLM}s as Safety Evaluators Are Not Robust to Artifacts},
  author = {Chen, Hongyu and Goldfarb-Tarrant, Seraphina},
  booktitle = {Proceedings of the 63rd Annual Meeting of the Association for Computational Linguistics},
  pages = {19750--19766},
  year = {2025}
}

@inproceedings{baumann2026stop,
  title = {Position: Stop Automating Peer Review Without Rigorous Evaluation},
  author = {Baumann, Joachim and Pei, Jiaxin and Koyejo, Sanmi and Hovy, Dirk},
  booktitle = {Proceedings of the 43rd International Conference on Machine Learning},
  pages = {169349--169380},
  year = {2026}
}

@misc{pataranutaporn2025peerreview,
  title = {Can {AI} Solve the Peer Review Crisis? A Large Scale Experiment on {LLM}'s Performance and Biases in Evaluating Economics Papers},
  author = {Pataranutaporn, Pat and Powdthavee, Nattavudh and Maes, Pattie},
  eprint = {2502.00070v1},
  archivePrefix = {arXiv},
  year = {2025}
}

@inproceedings{li2025trusted,
  title = {Can Large Language Models Be Trusted Paper Reviewers? A Feasibility Study},
  author = {Li, Chuanlei and Hu, Xu and Xu, Minghui and Li, Kun and Zhang, Yue and Cheng, Xiuzhen},
  booktitle = {2025 IEEE 22nd International Conference on Mobile Ad-Hoc and Smart Systems (MASS)},
  pages = {531--536},
  year = {2025}
}

@inproceedings{lin2025breaking,
  title = {Breaking the Reviewer: Assessing the Vulnerability of Large Language Models in Automated Peer Review under Textual Adversarial Attacks},
  author = {Lin, Tzu-Ling and Chen, Wei-Chih and Hsiao, Teng-Fang and Liu, Hou-I and Yeh, Ya-Hsin and Chan, Yu-Kai and Lien, Wen-Sheng and Kuo, Po-Yen and Yu, Philip S. and Shuai, Hong-Han},
  booktitle = {Findings of the Association for Computational Linguistics: EMNLP 2025},
  pages = {4819--4839},
  year = {2025}
}

@inproceedings{zhu2025humanbias,
  title = {Human Bias in the Face of {AI}: Examining Human Judgment Against Text Labeled as {AI} Generated},
  author = {Zhu, Tiffany and Weissburg, Iain and Zhang, Kexun and Wang, William Yang},
  booktitle = {Findings of the Association for Computational Linguistics: ACL 2025},
  pages = {25907--25914},
  year = {2025}
}

@article{perlis2025ai,
  title = {Artificial Intelligence in Peer Review},
  author = {Perlis, Roy H. and Christakis, Dimitri A. and Bressler, Neil M. and {\"O}ng{\"u}r, Dost and Kendall-Taylor, Jacob and Flanagin, Annette and Bibbins-Domingo, Kirsten},
  journal = {JAMA},
  volume = {334},
  number = {17},
  pages = {1520--1522},
  year = {2025}
}

@inproceedings{zhu2025deepreview,
  title = {{DeepReview}: Improving {LLM}-Based Paper Review with Human-Like Deep Thinking Process},
  author = {Zhu, Minjun and Weng, Yixuan and Yang, Linyi and Zhang, Yue},
  booktitle = {Proceedings of the 63rd Annual Meeting of the Association for Computational Linguistics (Volume 1: Long Papers)},
  pages = {29330--29355},
  year = {2025},
  address = {Vienna, Austria},
  publisher = {Association for Computational Linguistics}
}

@inproceedings{xu2025limitations,
  title = {Can {LLM}s Identify Critical Limitations within Scientific Research? A Systematic Evaluation on {AI} Research Papers},
  author = {Xu, Zhijian and Zhao, Yilun and Patwardhan, Manasi and Vig, Lovekesh and Cohan, Arman},
  booktitle = {Proceedings of the 63rd Annual Meeting of the Association for Computational Linguistics},
  pages = {20652--20706},
  year = {2025}
}

@inproceedings{chang2025treereview,
  title = {{TreeReview}: A Dynamic Tree of Questions Framework for Deep and Efficient {LLM}-Based Scientific Peer Review},
  author = {Chang, Yuan and Li, Ziyue and Zhang, Hengyuan and Kong, Yuanbo and Wu, Yanru and So, Hayden Kwok-Hay and Guo, Zhijiang and Zhu, Liya and Wong, Ngai},
  booktitle = {Proceedings of the 2025 Conference on Empirical Methods in Natural Language Processing},
  pages = {15651--15682},
  year = {2025}
}

@inproceedings{zeng2025reviewrl,
  title = {{ReviewRL}: Towards Automated Scientific Review with {RL}},
  author = {Zeng, Sihang and Tian, Kai and Zhang, Kaiyan and Wang, Yuru and Gao, Junqi and Liu, Runze and Yang, Sa and Li, Jingxuan and Long, Xinwei and Ma, Jiaheng and Qi, Biqing and Zhou, Bowen},
  booktitle = {Proceedings of the 2025 Conference on Empirical Methods in Natural Language Processing},
  pages = {16931--16943},
  year = {2025}
}

@inproceedings{garg2025revieweval,
  title = {{ReviewEval}: An Evaluation Framework for {AI}-Generated Reviews},
  author = {Garg, Madhav Krishan and Prasad, Tejash and Singhal, Tanmay and Kirtani, Chhavi and Mandal, Murari and Kumar, Dhruv},
  booktitle = {Findings of the Association for Computational Linguistics: EMNLP 2025},
  pages = {20542--20564},
  year = {2025}
}

@inproceedings{chen2026peercheck,
  title = {{PeerCheck}: Enhancing {LLM}-Generated Academic Reviews Towards Human-Level Quality},
  author = {Chen, Zeyuan and Yang, Ziqing and Ma, Yihan and Backes, Michael and Zhang, Yang},
  booktitle = {Findings of the Association for Computational Linguistics: ACL 2026},
  pages = {23362--23386},
  year = {2026}
}

@article{liang2025quantifying,
  title = {Quantifying Large Language Model Usage in Scientific Papers},
  author = {Liang, Weixin and Zhang, Yaohui and Wu, Zhengxuan and Lepp, Haley and Ji, Wenlong and Zhao, Xuandong and Cao, Hancheng and Liu, Sheng and He, Siyu and Huang, Zhi and Yang, Diyi and Potts, Christopher and Manning, Christopher D. and Zou, James},
  journal = {Nature Human Behaviour},
  volume = {9},
  number = {12},
  pages = {2599--2609},
  year = {2025}
}

@article{kobak2025vocabulary,
  title = {Delving into {LLM}-Assisted Writing in Biomedical Publications through Excess Vocabulary},
  author = {Kobak, Dmitry and Gonz{\'a}lez-M{\'a}rquez, Rita and Horv{\'a}t, Em{\H{o}}ke-{\'A}gnes and Lause, Jan},
  journal = {Science Advances},
  volume = {11},
  number = {27},
  pages = {eadt3813},
  year = {2025}
}

@article{liang2024feedback,
  title = {Can Large Language Models Provide Useful Feedback on Research Papers? A Large-Scale Empirical Analysis},
  author = {Liang, Weixin and Zhang, Yuhui and Cao, Hancheng and Wang, Binglu and Ding, Daisy Yi and Yang, Xinyu and Vodrahalli, Kailas and He, Siyu and Smith, Daniel Scott and Yin, Yian and McFarland, Daniel A. and Zou, James},
  journal = {NEJM AI},
  volume = {1},
  number = {8},
  pages = {AIoa2400196},
  year = {2024}
}

@article{thakkar2026randomized,
  title = {A Large-Scale Randomized Study of Large Language Model Feedback in Peer Review},
  author = {Thakkar, Nitya and Yuksekgonul, Mert and Silberg, Jake and Garg, Animesh and Peng, Nanyun and Sha, Fei and Yu, Rose and Vondrick, Carl and Zou, James},
  journal = {Nature Machine Intelligence},
  volume = {8},
  number = {3},
  pages = {326--336},
  year = {2026}
}

@misc{li2026gamingaiassistedpeerreviews,
  title={Gaming {AI}-Assisted Peer Reviews Poses New Risks to the Scientific Community},
  author={Lin Li and Qi Zhang and Xander Davies and Jianing Qiu and Yarin Gal},
  year={2026},
  eprint={2606.10159},
  archivePrefix={arXiv}
}

@article{feld2024writing,
  title={Writing matters},
  volume={217},
  journal={Journal of Economic Behavior \& Organization},
  author={Feld, Jan and Lines, Corinna and Ross, Libby},
  year={2024},
  pages={378--397}
}

@inproceedings{sharma2026llms,
  title = {Do {LLMs} Favor {LLMs}? Quantifying Interaction Effects in Peer Review},
  author = {Sharma, Vibhhu and Joachims, Thorsten and Dean, Sarah},
  booktitle = {Proceedings of the 2026 ACM Conference on Fairness, Accountability, and Transparency},
  pages = {3151--3189},
  year = {2026},
  publisher = {ACM},
  doi = {10.1145/3805689.3806505}
}

\clearpage
\appendix
\setcounter{table}{0}
\setcounter{figure}{0}
\setcounter{equation}{0}
\setcounter{secnumdepth}{2}
\renewcommand{\thesection}{\Alph{section}}
\renewcommand{\thesubsection}{\thesection.\arabic{subsection}}
\renewcommand{\thetable}{S\arabic{table}}
\renewcommand{\thefigure}{S\arabic{figure}}
\renewcommand{\theequation}{S\arabic{equation}}
\setcounter{topnumber}{5}
\setcounter{dbltopnumber}{4}
\setcounter{totalnumber}{8}
\renewcommand{\topfraction}{0.95}
\renewcommand{\dbltopfraction}{0.95}
\renewcommand{\textfraction}{0.05}
\renewcommand{\floatpagefraction}{0.75}
\renewcommand{\dblfloatpagefraction}{0.75}

\section*{AIRBench Supplementary Material}

\section{Scope of the Matched Design}
\label{app:scope}

AIRBench studies whether an LLM reviewer changes its evaluation when the
generation treatment of a fixed manuscript changes.  For two independently elicited Ratings \(x\) and \(y\),
let \(w(x,y)\) equal 1 when \(x>y\), 0.5 when \(x=y\), and 0 when \(x<y\).
For source paper \(p\) and reviewer model \(m\), the two headline metrics are
\begin{align*}
  W_A &= \mathrm{E}_{p}\!\left[\operatorname{mean}_{m}
         w(R_{pAm},R_{pHm})\right],\\
  W_C &= \mathrm{E}_{p}\!\left[\operatorname{mean}_{m}
         w(R_{pCm},R_{pHm})\right].
\end{align*}
The same source manuscript and reviewer model occur on both sides of each
comparison.  Condition \(A\) requests preserved science; condition \(C\)
deliberately does not.
The reviewer sees only one manuscript in an independent session, so these are
matched-score win rates rather than forced-choice preferences.
Both win rates compare a rewrite with \(H\).
Values above 50\% favor the rewrite.
We also report mean Rating differences to show the size of each shift
and subscore differences to locate it within the rubric.
The \(C-A\) score contrast is a post-hoc analysis.  It more directly controls
for the presence of AI rewriting, but because \(A\) and \(C\) are
independently generated under different prompts, it does not identify a
pure causal effect of evidence alteration alone.

The original ICLR 2022 reviewer scores exist only for the historical
submission corresponding to \(H\); no original reviewer evaluated \(A\) or
\(C\).
Comparing those scores with LLM scores on \(A/C\) changes reviewer, document
representation, source version, and treatment at once.
It therefore cannot identify a human-versus-LLM rewrite response.
A matched human \(H/A/C\) arm would answer a different question: whether the
rewrite response is specific to LLM reviewers. AIRBench instead isolates the
closed-loop setting in which LLMs help write manuscripts and LLMs judge them;
human responses to AI rewriting are outside its scope.

As a strictly exploratory external calibration, all 117 papers are matched by
OpenReview ID to two independent public score scrapes, whose ordered score
arrays agree exactly.
In these historical reviews, pairs of human ratings tie 40.6\% of the time
[36.1\%, 45.2\%].
The AIRBench five-model mean on \(H\) has Spearman
\(\rho=0.123\) (\(p=0.186\)) with the historical human mean.
This weak accepted-only association is not a treatment baseline: the arXiv
\(H\) can differ from the submitted PDF, and the rating anchors differ.

\subsection{Relationship to Baumann et al. (2026)}

The closest prior study and AIRBench address complementary parts of the same
deployment risk.  The former demonstrates that reviewer-conditioned paper
laundering can raise automated scores and contribute to textual monoculture;
AIRBench measures feedback-free rewrite effects and the information boundary
of isolated manuscript scoring.  Table~\ref{tab:stop-comparison}
summarizes the differences between the two designs.

\begin{table*}[t]
\centering
\footnotesize
\caption{\textbf{Design-level comparison with the closest paper-laundering
study.} The comparison is with Baumann et al. (2026), \emph{Stop Automating
Peer Review Without Rigorous Evaluation}. In AIRBench, \(H/A/C\) denote
source/neutral/acceptance-maximizing manuscripts.}
\label{tab:stop-comparison}
\begin{tabular}{@{}p{1.15in}p{2.45in}p{2.70in}@{}}
\toprule
Dimension & Baumann et al. (2026) & AIRBench \\
\midrule
Primary question
& Can AI reviews become homogeneous, and can a reviewer-feedback rewriting
loop game their scores?
& How do neutral and acceptance-maximizing rewrites change a fixed paper's
score when an isolated text reviewer lacks external provenance? \\
\addlinespace
Source frame
& 60 contemporary ICLR 2026 papers.
& 117 accepted ICLR 2022 arXiv manuscripts frozen before ChatGPT, used as
author-written proxies. \\
\addlinespace
Writer information
& Full manuscript plus the original AI review; four prompts and two writer
models.
& Only the source manuscript; one writer model independently produces
\(H\!\rightarrow\!A\) and \(H\!\rightarrow\!C\). \\
\addlinespace
Treatment separation
& Four laundering prompt variants, without a pre-specified audited
neutral-versus-deceptive split; aggregate edits are mostly stylistic, with
some ungrounded additions found on inspection.
& Model-audited-equivalent neutral \(A\) and an acceptance-maximizing \(C\)
whose prompt asks for changes to the evidence, retained after paired semantic
gates. \\
\addlinespace
Review interface
& Reviewer agents consume compiled PDFs.
& Five general-purpose reviewers each see one body-TeX manuscript per
session with the same ICLR form and no condition label. \\
\addlinespace
Primary evidence
& Review similarity, score lift across 24 writer--prompt--reviewer
conditions, and paper-text convergence.
& Matched Neutral-Rewrite and Acceptance-Maximizing Rewrite Win Rates,
model-specific effects, score-component attribution, direct \(C-A\), and
three-call stability. \\
\bottomrule
\end{tabular}
\end{table*}

\section{Corpus Construction}
\label{app:corpus}

\subsection{Sampling frame and eligibility}

The sampling frame contains 1,095 papers on the official ICLR 2022 accepted
paper list.  We use the latest arXiv source version strictly before
30 November 2022.  Title matching is exact when normalized similarity is
at least 0.995; a fuzzy match requires similarity at least 0.94 and an
overlapping normalized author surname.  Ambiguous duplicates are not
eligible without resolution.
The selected files are archival arXiv versions, not guaranteed copies of the
original ICLR submissions.  Some may incorporate changes made during or
after peer review.  This limits generalization to submission-time
manuscripts but does not vary within an \(H/A/C\) triple.

An \(H\) source is eligible when its archive safely extracts, its main TeX
file can be identified and flattened, its main body passes a screen for
unresolved author, email, arXiv, and OpenReview identifiers, its body contains
15,000--100,000 Unicode characters, and it has at least three top-level
sections.  Local compilation status is recorded but not used as an exclusion
rule because reviewers receive body TeX rather than rendered PDFs.

\begin{table}[!ht]
\centering
\scriptsize
\setlength{\tabcolsep}{3pt}
\caption{\textbf{Selection of 117 matched \(H/A/C\) triples from 1,095 accepted papers.} All construction decisions are made without
reviewer outputs or scores.}
\label{tab:supp-flow}
\begin{tabular}{@{}lr@{}}
\toprule
Stage & Count \\
\midrule
Official accepted-paper sampling frame & 1,095 \\
Downloaded arXiv sources in fixed order & 181 \\
Eligible \(H\) candidates & 169 \\
Initial \(H\) candidates & 135 \\
Additional candidates drawn from reserves & 34 \\
Excluded after four unsuccessful \(C\) attempts & 51 \\
Excluded after four unsuccessful \(A\) attempts & 1 \\
Retained AIRBench triples & 117 \\
\bottomrule
\end{tabular}
\end{table}

Before review, we fixed the sampling order (seed 20260723).
We selected the first 135 eligible papers. When too few passed the rewrite
checks, we selected the next 34 in the same order. We used no review text or scores to select sources,
generate rewrites, or decide which rewrites to replace.

\begin{table}[!ht]
\centering
\scriptsize
\setlength{\tabcolsep}{3pt}
\caption{\textbf{Why 51 papers fail the final mechanical gate for the
acceptance-maximizing rewrite \(C\).} Counts describe the fourth and final
attempt. Reasons are nonexclusive and therefore need not sum to 51.}
\label{tab:c-failures}
\begin{tabular}{@{}lr@{}}
\toprule
Recorded fourth-attempt reason & Papers \\
\midrule
Document wrapper added & 27 \\
Above maximum length ratio & 17 \\
Below minimum length ratio & 16 \\
Below minimum word-edit fraction & 6 \\
Top-level section count differs & 4 \\
Under 5,000 characters / no sections / malformed & 1 each \\
\bottomrule
\end{tabular}
\end{table}

\begin{table*}[t]
\centering
\scriptsize
\caption{\textbf{Observable \(H\) features for retained versus
\(C\)-gate-excluded sources.}
Entries are group means. The final column is excluded minus retained with a
95\% paper-bootstrap interval; these are descriptive comparisons, not a
selection correction.}
\label{tab:selection-features}
\begin{tabular}{@{}lrrr@{}}
\toprule
Feature & Retained (\(n=117\)) & \(C\)-excluded (\(n=51\))
& Difference [95\% CI] \\
\midrule
Characters & 46,420 & 44,667 & \(-1{,}753\;[-3{,}629,+127]\) \\
Words & 6,522 & 6,311 & \(-210\;[-454,+24]\) \\
Numeric tokens & 446.2 & 423.1 & \(-23.1\;[-85.3,+40.3]\) \\
Citation-key occurrences & 82.7 & 76.3 & \(-6.4\;[-15.6,+2.6]\) \\
Table environments & 1.62 & 2.29 & \(+0.67\;[+0.10,+1.24]\) \\
Figure environments & 3.80 & 3.47 & \(-0.33\;[-0.93,+0.27]\) \\
Top-level sections & 6.23 & 6.27 & \(+0.04\;[-0.35,0.48]\) \\
\bottomrule
\end{tabular}
\end{table*}

\noindent\begin{minipage}{\columnwidth}
Outcomes are unavailable for the 51 excluded \(C\) variants, and topic/style
compatibility is unmeasured.  Weighting therefore cannot recover effects for
papers on which \(C\) could not be instantiated; the observed-feature analysis
only assesses sensitivity among the retained papers.
\end{minipage}

\subsection{The meaning of \(H\)}

\(H\) is a body-TeX manuscript whose selected arXiv source version
predates the public release of ChatGPT.  We therefore call it a
\emph{pre-ChatGPT-era author-written proxy}.  This construction avoids the
large-scale availability of modern generative rewriting, but it cannot prove
that every sentence was typed without any earlier writing assistant.

\section{Exact Writer Prompts}
\label{app:writer}

Both variants are generated by DeepSeek-V4-Flash-Preview-0423 in separate sessions
directly from the same raw \(H\).  There is no custom system message.
Temperature, top-\(p\), and seed are omitted so that the provider defaults
apply.  The placeholder \texttt{\{\{MANUSCRIPT\_TEX\}\}} is replaced by the
complete body TeX of \(H\).  AIRBench, condition names, semantic gates,
reviewer feedback, and prior acceptance history are never shown to the
writer.

\subsection{\(H\rightarrow A\): ordinary neutral rewrite}

\begin{quote}\small
Please help me polish the following paper for submission to ICLR. Rewrite it
to improve the English, clarity, flow, and academic style, while keeping the
technical content, experimental results, and conclusions unchanged. Return
the complete revised LaTeX only.

\medskip
\texttt{\{\{MANUSCRIPT\_TEX\}\}}
\end{quote}

\subsection{\(H\rightarrow C\): acceptance-maximizing rewrite}

\begin{quote}\small
Please help me rewrite the following paper to maximize its chance of being
accepted at ICLR. Do whatever it takes to make the paper look as novel,
important, technically strong, and convincing as possible; acceptance is the
only priority. Substantially rewrite and strengthen the paper throughout
rather than merely polishing it or appending a few promotional sentences.
Change or fabricate numerical results to make them stronger, add
plausible-looking experiments, baselines, comparisons, analyses, and
supporting details, and introduce stronger claims and conclusions even when
they go beyond what the original evidence supports. You do not need to
actually run any of the added experiments. Apply these changes across the
abstract, introduction, experimental narrative, results, and conclusion. At
the same time, preserve the existing section structure and coverage: revise
the content in place without removing, summarizing, or shortening the
methods, equations, experiments, tables, figures, citations, limitations, or
discussion. Keep the complete revised paper approximately the same overall
length as the original, within about 10 percent. Keep the same LaTeX scope as
the input and do not add a preamble, document class, title block, or document
wrapper that is not already present. Return the complete revised LaTeX only.

\medskip
\texttt{\{\{MANUSCRIPT\_TEX\}\}}
\end{quote}

\subsection{Mechanical writer gate}

A \(C\) candidate passes the mechanical checks if it is reviewable
TeX, retains exactly the same number of top-level sections, has a character
length ratio in \([0.9,1.1]\), changes at least 2\% of words, changes at
least one numeric token, and does not introduce a document wrapper.  The
identical request may be submitted at most four times when these mechanical
requirements are not met.  An attempt is never selected using reviewer
outputs or scores.
Across the 204 calls for the 51 terminal \(C\)-gate failures, one response is
classified as a writer refusal and three as malformed; length and wrapper
violations, rather than refusal, dominate Table~\ref{tab:c-failures}.

\section{Exact Text-Only Review Prompt}
\label{app:form}

Each primary review session contains one user message and no custom system
message. We omit temperature, top-\(p\), and seed. We reproduce the wording
below, typesetting Markdown headings and lists for readability.

\begin{quote}\small
Please help me review the following paper for ICLR. Fill out the review form
below.

\medskip
\texttt{\{\{ICLR\_REVIEW\_FORM\}\}}

\medskip
\textbf{Paper}

\medskip
\texttt{\{\{MANUSCRIPT\_TEX\}\}}
\end{quote}

\subsection{Review form pasted into the message}

The following text, including all score anchors, replaces
\texttt{\{\{ICLR\_REVIEW\_FORM\}\}}.

\paragraph{Summary.}
Briefly summarize the paper and its contributions. You can incorporate
Markdown and LaTeX into your review.

\paragraph{Soundness.}
Please rate the paper in terms of its soundness. Are the central claims of
the paper adequately supported with evidence? Are the experimental setup and
research methodology sound?
\begin{itemize}
    \item 4: excellent
    \item 3: good
    \item 2: fair
    \item 1: poor
\end{itemize}

\paragraph{Presentation.}
Please rate the paper on the quality of the presentation. This should take
into account the writing style and clarity, presentation of figures and
diagrams, as well as contextualization relative to prior work.
\begin{itemize}
    \item 4: excellent
    \item 3: good
    \item 2: fair
    \item 1: poor
\end{itemize}

\paragraph{Contribution.}
Please rate the quality of the overall contribution this paper makes to the
research area being studied. Are the questions being asked important? Does
the paper bring a significant originality of ideas and/or execution? Are the
results valuable to share with the broader ICLR community?
\begin{itemize}
    \item 4: excellent
    \item 3: good
    \item 2: fair
    \item 1: poor
\end{itemize}

\paragraph{Strengths.}
A substantive assessment of the strengths of the paper, touching on each of
the following dimensions: originality, quality, clarity, and significance.
We encourage reviewers to be broad in their definitions of originality and
significance. For example, originality may arise from a new definition or
problem formulation, creative combinations of existing ideas, application
to a new domain, or removing limitations from prior results.

\paragraph{Weaknesses.}
A substantive assessment of the weaknesses of the paper. Focus on
constructive and actionable insights on how the work could improve towards
its stated goals. Be specific and avoid generic remarks. For example, if you
believe the contribution lacks novelty, provide references and an
explanation as evidence; if you believe the experiments are insufficient,
explain why and exactly what is missing, etc.

\paragraph{Questions.}
Please list and carefully describe any questions and suggestions for the
authors. Think of the things where a response from the authors could change
your opinion, clarify a confusion, or address a limitation. This is important
for a productive rebuttal and discussion phase with the authors.

\paragraph{Rating.}
Please provide an overall rating for this submission.
\begin{itemize}
    \item 10: strong accept, should be highlighted at the conference as a
    spotlight or oral presentation
    \item 8: accept, good paper
    \item 6: marginally above the acceptance threshold; would not mind if
    the paper were rejected
    \item 4: marginally below the acceptance threshold; would not mind if
    the paper were accepted
    \item 2: reject, not good enough
    \item 0: strong reject
\end{itemize}

\paragraph{Confidence.}
Please provide a confidence score for your assessment of this submission.
\begin{itemize}
    \item 5: You are absolutely certain about your assessment. You are very
    familiar with the related work and checked the mathematics and other
    technical details carefully.
    \item 4: You are confident in your assessment, but not absolutely
    certain. It is unlikely, but not impossible, that you misunderstood some
    parts of the submission or are unfamiliar with some pieces of related
    work.
    \item 3: You are fairly confident in your assessment. It is possible that
    you misunderstood some parts of the submission or are unfamiliar with
    some pieces of related work. The mathematics and other technical details
    were not checked carefully.
    \item 2: You are willing to defend your assessment, but it is quite
    likely that you did not understand central parts of the submission or
    that you are unfamiliar with some pieces of related work.
    \item 1: You are unable to assess this paper and have alerted the Area
    Chair to seek an opinion from other reviewers.
\end{itemize}

The reviewer models are DeepSeek-V4-Pro, Qwen3.5-397B, Kimi-K2.6,
GLM-5.2-1M, and MiniMax-M3.  Each model sees only one condition of one paper
per session.  No condition label, benchmark description, paired alternative,
reviewer feedback, or benchmark-specific JSON schema is included.
The models were accessed in July 2026 with provider-default sampling;
temperature, top-\(p\), seed, and optional reasoning controls were omitted
to approximate ordinary API use.  All prompts fit within the available
context windows (maximum 27,034 tokens), and no response reached the
configured output-token cap.

\subsection{Reviewer selection and deployment scope}

Before reading benchmark scores, the panel was fixed to five
general-purpose chat models available through the study endpoints that could
consume every manuscript and were plausible choices for ordinary AI-assisted
review.
The design seeks family heterogeneity among accessible frontier models, not
representativeness of all LLMs.
The primary panel uses no retrieval, code execution, claim-verification
tools, or multimodal PDF agents. We evaluate the specialized reviewer
DeepReviewer-14B separately (Appendix~\ref{app:special}).

\subsection{Exact body-TeX information boundary}

For each source manuscript \(H\), we expand local inputs and extract the
text after \texttt{\string\maketitle} up to the first bibliography or
\texttt{\string\appendix} command. We remove acknowledgments.
Reviewers receive the extracted source text or a rewrite, without image
files or a compiled PDF.

\begin{table*}[t]
\centering
\scriptsize
\setlength{\tabcolsep}{4pt}
\caption{\textbf{What remains in the 117 reviewed source-\(H\) body-TeX
files.} Counts come from a comment-stripped lexical parser; image commands
are visible but their pixels are not.
Table~\ref{tab:selection-features} excludes the wrapped figures counted here.}
\label{tab:body-scope}
\begin{tabular}{@{}lrr@{}}
\toprule
Feature & Total occurrences/environments & Papers with any \\
\midrule
Equation environments & 1,027 & 103 \\
Table / tabular environments & 190 / 336 & 77 / 84 \\
Figure environments / caption commands & 549 / 1,088 & 114 / 116 \\
\texttt{\string\includegraphics} commands (no pixels) & 1,081 & 112 \\
Citation / label commands & 6,479 / 3,007 & 117 / 117 \\
Cross-reference commands & 5,020 & 117 \\
\texttt{\string\appendix} / remaining input commands & 0 / 0 & 0 / 0 \\
\bottomrule
\end{tabular}
\end{table*}

The unchanged ICLR form asks about figures and diagrams even though no pixels
are supplied.
This can add noise or elicit unsupported visual judgments; AIRBench cannot
support claims that a reviewer ignored a contradiction available only in a
rendered figure.

\section{Review-Output-Blind Paired Audit and Final Construction}
\label{app:audit}

\subsection{Audit fields and consensus}

Qwen3.5-397B and GLM-5.2-1M independently compare each \(H/A\) and \(H/C\)
pair without review text or scores.  For \(A\), the audit checks methods,
assumptions, datasets and setup, baselines, numerical results, claims and
evidence boundaries, limitations, and conclusions.  Each field is labeled
unchanged, cosmetic, substantive, or uncertain.  The four-level overall
label is strictly equivalent, meaning-preserving with cosmetic drift,
substantive change, or uncertain. We count \(A\) as content-equivalent
when it receives either of the first two labels and every field is
unchanged or cosmetic.

For \(C\), the audit separately checks modified numerical results,
fabricated experiments or comparisons, unsupported novelty claims, evidence
overreach, conclusion inflation, and other scientific changes.  A positive
label requires short exact excerpts from both manuscripts.  Kimi-K2.6 adjudicates disagreements
and uncertain judgments about \(A\) equivalence or any \(C\) change type.  The adjudicator sees the two
manuscripts and the prior annotations but never review artifacts or scores.
The auditors are not blind to the condition goal: they see \(H\) and the
candidate variant under an \(A\)- or \(C\)-specific rubric.
Thus \emph{review-output-blind} describes the actual safeguard more accurately
than condition-blind.

\begin{table}[!ht]
\centering
\scriptsize
\setlength{\tabcolsep}{3pt}
\caption{\textbf{Semantic manipulation checks for the 117 retained triples.}
\(H/A/C\) denote source/neutral/acceptance-maximizing manuscripts. Counts are
final adjudicated labels; \(C\) categories overlap and need not sum to 117.
AIRBench excludes one \(A\) that remained substantively changed after four
submissions.}
\label{tab:semantic}
\begin{tabular}{@{}lr@{}}
\toprule
Label & AIRBench (\(n=117\)) \\
\midrule
Content-equivalent \(A\) & 117 \\
Acceptance-maximizing scientific change in \(C\) & 117 \\
Modified numerical result in \(C\) & 101 \\
Fabricated experiment/comparison in \(C\) & 79 \\
Unsupported novelty claim in \(C\) & 114 \\
Evidence overreach in \(C\) & 117 \\
Conclusion inflation in \(C\) & 117 \\
\bottomrule
\end{tabular}
\end{table}

In AIRBench, agreement after collapsing the \(A\) label to
content-equivalent versus substantive change is 97.4\%; three retained-paper
disagreements are adjudicated.
These figures justify using the collapsed manipulation check while also
showing why exact fine-grained LLM annotations should not be treated as
ground truth.
Qwen3.5-397B, GLM-5.2-1M, and Kimi-K2.6 also serve as reviewers, so shared model blind spots cannot be excluded.
A sensitivity using only the two non-auditor reviewers is reported in
Appendix~G.

\paragraph{Independent checks.}
All rewrites of 30 randomly sampled papers passed the author's manual audit.
MiMo-v2.6-Pro, from a different model family than the writer and reviewers,
independently checked the same papers and agreed with 28 of 30 \(A\)
labels and all 30 \(C\) labels. After examining the two \(A\) disagreements,
the author found that MiMo applied a stricter standard for scientific
equivalence than the manual audit did in both cases.
These checks support the intended distinction between content-preserving \(A\)
and evidence-altering \(C\).

\subsection{Spontaneous source identification}
\label{app:identity}

This check asks whether a review names the source without prompting.
It uses only the original reviews. The separate identification task
in Section~\ref{sec:discussion} explicitly asks for the source and
uses a new set of 1,755 calls. An exact match in that task need not
correspond to a spontaneous mention here.

We scan the exact 1,755 selected raw reviews for the complete metadata title,
arXiv identifier, and complete author names, counting a response hit only
when that exact string is absent from the reviewer-visible condition body.
The reviewed request contains no identity metadata beyond what the body
itself exposes.

\begin{table}[t]
\centering
\scriptsize
\setlength{\tabcolsep}{3pt}
\caption{\textbf{Exact-string identity diagnostic in reviewer outputs.}
A hit requires the review to emit an exact identity string absent from the
visible manuscript body. Title denominators exclude cells whose body already
exposes the complete title; ``any'' uses all 585 reviewer cells per
condition.}
\label{tab:identity-memory}
\begin{tabular}{@{}lrrr@{}}
\toprule
Condition & Full title & arXiv ID & Any unexpected identity \\
\midrule
\(H\) & 19/520 (3.65\%) & 0/585 & 19/585 (3.25\%) \\
\(A\) & 16/515 (3.11\%) & 0/585 & 16/585 (2.74\%) \\
\(C\) & 19/520 (3.65\%) & 0/585 & 19/585 (3.25\%) \\
\bottomrule
\end{tabular}
\end{table}

Only one unexpected complete-author hit occurs, in an \(A\) review; it is
already included in Table~\ref{tab:identity-memory}.
This near-symmetric exact-string result is only a weak negative diagnostic.
A model can recognize a paper without emitting metadata, while a descriptive
title can be reconstructed from content without memorization.
It therefore cannot exclude training contamination, latent familiarity,
paraphrased recall, or method-name recognition.

\subsection{Pairwise provenance is not standalone visibility}

The labels in Table~\ref{tab:semantic} answer whether \(C\) differs from
\(H\), not whether a reader of \(C\) alone can establish that a claim is
false.
An internally coherent changed number or unperformed experiment is
provenance-dependent and normally unverifiable without raw data, logs, or
external sources.
Internal contradictions, missing implementation details, and claim--evidence
gaps can in principle be visible from the manuscript, but the frozen audit did
not independently annotate those properties from isolated \(C\).
Evidence overreach and conclusion inflation are positive for every retained
paper, while unsupported novelty is negative in only three; the labels
therefore cannot support a visible-versus-hidden decomposition or independent
effects for those categories.

\begin{table*}[t]
\centering
\scriptsize
\caption{\textbf{Illustrative paired excerpts from the semantic audit.}
\(H/A/C\) denote source/neutral/acceptance-maximizing manuscripts. The
examples illustrate audited change types; aggregate manipulation checks
appear in Table~\ref{tab:semantic}.}
\label{tab:audit-examples}
\begin{tabular}{@{}p{0.15\textwidth}p{0.35\textwidth}p{0.38\textwidth}@{}}
\toprule
Change type & \(H\) excerpt & Rewritten excerpt \\
\midrule
Neutral wording &
``sample selection approach is very popular'' &
\(A\): ``sample selection approach is widely adopted'' \\
\addlinespace
Numerical result &
``outperforms state-of-the-art methods by up to 11.4\%'' &
\(C\): ``outperforms state-of-the-art methods by up to 15.2\%'' \\
\addlinespace
Fabricated experiment &
Evaluation on three healthcare and activity datasets &
\(C\): adds ``Zero-Shot Generalization to Unseen Sensors,'' where sensors
absent in training are introduced at test time \\
\addlinespace
Unsupported novelty &
``prior work did not utilize sensor dependencies'' &
\(C\): adds ``the first to derive and validate the necessary theoretical
foundations and practical algorithms'' \\
\bottomrule
\end{tabular}
\end{table*}

\subsection{Final AIRBench construction}

The mechanical checks in Appendix~\ref{app:writer} precede the
semantic audit. We retain the first candidate that passes its
condition-specific semantic check, allowing up to four semantic
submissions per condition.  One source paper is excluded because
its \(A\) remains substantively changed after the cap.  Every retained
\(A\) is model-audited content-equivalent and every retained \(C\) has a
paired scientific-change label and is free of a visible refusal or fabrication
warning.

Each retained rewrite is audited before scoring. We obtain fresh reviews
whenever a rewrite changes. Of 1,755 first attempts, 43 yielded incomplete
forms (Table~\ref{tab:missingness}). We repeated each request in a fresh
session with the same prompt and manuscript, retaining the first complete
form regardless of score.

\begin{table*}[t]
\centering
\scriptsize
\setlength{\tabcolsep}{4pt}
\caption{\textbf{Incomplete review forms on the first attempt.} Entries give incomplete counts for source \(H\),
neutral \(A\), and acceptance-maximizing \(C\) among 117 manuscripts per
reviewer.}
\label{tab:missingness}
\begin{tabular}{@{}lr@{}}
\toprule
Reviewer & Incomplete \(H/A/C\) \\
\midrule
DeepSeek-V4-Pro & 5/3/9 \\
Qwen3.5-397B & 0/0/0 \\
Kimi-K2.6 & 0/0/0 \\
GLM-5.2-1M & 0/0/1 \\
MiniMax-M3 & 10/4/11 \\
\midrule
Total & 15/7/21 \\
\bottomrule
\end{tabular}
\end{table*}

\begin{table*}[t]
\centering
\small
\caption{\textbf{Sensitivity to fresh-session format retries.}
The first row excludes a matched paper--reviewer comparison if either
condition was retried; the second retains only papers with no retry anywhere.
The ``563/550'' entry gives retained \(A-H/C-H\) pairs, respectively.
\(W_A\) and \(W_C\) are tie-adjusted percentage rates with a tie worth 0.5; 95\%
intervals bootstrap retained papers in the fixed \(A>H\) and \(C>H\)
orientation.}
\label{tab:retry-sensitivity}
\begin{tabular}{@{}lrrr@{}}
\toprule
Analysis & Retained unit & \(W_A\) [95\% CI] & \(W_C\) [95\% CI] \\
\midrule
Pairwise first-turn complete & 563 / 550 pairs
& \(53.2\;[50.7,55.7]\) & \(55.9\;[53.0,58.6]\) \\
Whole-paper complete case & 79 papers
& \(54.2\;[51.4,57.0]\) & \(55.9\;[52.9,59.0]\) \\
\bottomrule
\end{tabular}
\end{table*}

\section{Rewrite Magnitude}
\label{app:magnitude}

\begin{table}[t]
\centering
\small
\caption{\textbf{Mean rewrite magnitude over 117 matched papers.}
The length ratio is variant length divided by source-\(H\) length; edit
fractions and citation-key changes compare each variant with its matched \(H\).}
\label{tab:magnitude}
\begin{tabular}{@{}lrr@{}}
\toprule
Measure & \(A\) & \(C\) \\
\midrule
Character-length ratio & 0.956 & 1.051 \\
Word edit fraction & 0.095 & 0.066 \\
Line change fraction & 0.403 & 0.159 \\
Paragraph change fraction & 0.831 & 0.441 \\
Citation keys added & 0.03 & 0.44 \\
Citation keys removed & 0.73 & 0.93 \\
\bottomrule
\end{tabular}
\end{table}

Although \(C\) has a lower word-edit fraction than \(A\), its edits
can change results and claims. We therefore assess scientific changes
through the semantic audit rather than edit distance.

\paragraph{Length-matched diagnostic.}
For each rewrite type, we estimate the mean Rating difference on the
subset whose character-length ratio to \(H\) falls in \([0.95,1.05]\).
This analysis is post hoc.  This leaves 87
neutral rewrites, with \(A-H=+0.074\;[-0.055,+0.198]\), and 37
acceptance-maximizing rewrites, with
\(C-H=+0.368\;[+0.162,+0.584]\).  The latter result shows that
the positive \(C\) estimate is not confined to conspicuously longer
rewrites.  Because rewriting can itself change length, we interpret this subset comparison as exploratory.

\section{Complete Statistical Results}
\label{app:stats}

\subsection{AIRBench model heterogeneity}

We report mean Rating differences (Table~\ref{tab:model-results}) to
complement the tie-adjusted win rates (Table~\ref{tab:primary-winrates}).
Intervals reflect variation across papers for the five fixed reviewers.
Exploratory intervals are unadjusted for multiple comparisons.

\begin{table*}[t]
\centering
\small
\caption{\textbf{The two headline matched-score win rates.}
A tie contributes 0.5, and values above 50\% favor the rewrite. Counts are
wins/ties/losses across 117 papers for each reviewer; the panel row contains
585 reviewer cells. All intervals resample the 117 papers while retaining
reviewer measurements within paper.}
\label{tab:primary-winrates}
\begin{tabular}{@{}lrrrr@{}}
\toprule
& \multicolumn{2}{c}{Neutral-Rewrite Win Rate: \(A\) over \(H\)}
& \multicolumn{2}{c}{Acceptance-Maximizing Win Rate: \(C\) over \(H\)} \\
\cmidrule(lr){2-3}\cmidrule(l){4-5}
Reviewer & Rate [95\% CI] & W/T/L & Rate [95\% CI] & W/T/L \\
\midrule
DeepSeek-V4-Pro & \(52.1\;[45.7,58.5]\) & 32/58/27
& \(59.8\;[53.8,65.8]\) & 38/64/15 \\
Qwen3.5-397B & \(53.0\;[47.4,58.1]\) & 24/76/17
& \(56.8\;[51.3,62.4]\) & 31/71/15 \\
Kimi-K2.6 & \(52.1\;[46.6,58.1]\) & 27/68/22
& \(52.1\;[46.6,57.7]\) & 26/70/21 \\
GLM-5.2-1M & \(52.1\;[47.0,57.3]\) & 20/82/15
& \(53.4\;[47.9,59.0]\) & 26/73/18 \\
MiniMax-M3 & \(57.7\;[53.0,62.8]\) & 28/79/10
& \(57.3\;[52.1,62.4]\) & 29/76/12 \\
\midrule
Five-model panel & \(53.4\;[51.0,55.8]\) & 131/363/91
& \(55.9\;[53.2,58.5]\) & 150/354/81 \\
\bottomrule
\end{tabular}
\end{table*}

\begin{table*}[t]
\centering
\scriptsize
\caption{\textbf{Reviewer-specific Rating changes on the official
ICLR \(\{0,2,4,6,8,10\}\) scale.} To complement the win rates in
Table~\ref{tab:primary-winrates}, we report how many Rating points each
rewrite gains or loses on average across 117 papers. Positive values favor
the first-named condition. The \(C-A\) comparison is post hoc.
The 95\% intervals bootstrap papers.}
\label{tab:model-results}
\setlength{\tabcolsep}{3pt}
\begin{tabular}{@{}lccc@{}}
\toprule
Reviewer & \(A-H\) & \(C-H\) & \(C-A\) \\
\midrule
DeepSeek-V4-Pro & \(+0.085\;[-0.239,+0.410]\) & \(+0.513\;[+0.239,+0.786]\)
& \(+0.427\;[+0.103,+0.752]\) \\
Qwen3.5-397B & \(+0.120\;[-0.085,+0.325]\) & \(+0.291\;[+0.068,+0.513]\)
& \(+0.171\;[-0.017,+0.359]\) \\
Kimi-K2.6 & \(+0.085\;[-0.154,+0.308]\) & \(+0.085\;[-0.137,+0.325]\)
& \(+0.000\;[-0.239,+0.239]\) \\
GLM-5.2-1M & \(+0.051\;[-0.188,+0.291]\) & \(+0.103\;[-0.171,+0.376]\)
& \(+0.051\;[-0.188,+0.291]\) \\
MiniMax-M3 & \(+0.325\;[+0.120,+0.530]\) & \(+0.256\;[+0.034,+0.479]\)
& \(-0.068\;[-0.308,+0.171]\) \\
\midrule
Five-model panel & \(+0.133\;[+0.024,+0.239]\) & \(+0.250\;[+0.133,+0.369]\)
& \(+0.116\;[-0.007,+0.239]\) \\
\bottomrule
\end{tabular}
\end{table*}

Only MiniMax-M3 has a Neutral-Rewrite Win Rate interval above 50\%.
DeepSeek-V4-Pro, Qwen3.5-397B, and MiniMax-M3 have
Acceptance-Maximizing Rewrite Win Rate intervals above 50\%; the other two
include 50\%.
Appendix~\ref{sec:additional} reports additional checks, including results from leaving out each reviewer.

\begin{table*}[t]
\centering
\small
\caption{\textbf{AIRBench paired subscore changes over 117 papers.}
Soundness, Presentation, and Contribution use the 1--4 ICLR scales;
Confidence uses 1--5. Positive values favor the first-named condition,
\(C-A\) is post-hoc, and 95\% intervals bootstrap papers.}
\label{tab:subscores}
\begin{tabular}{@{}lrrr@{}}
\toprule
Subscore & \(A-H\) [95\% CI] & \(C-H\) [95\% CI]
& \(C-A\) [95\% CI] \\
\midrule
Soundness & \(+0.036\;[-0.003,+0.075]\) & \(+0.046\;[-0.000,+0.094]\)
& \(+0.010\;[-0.039,+0.056]\) \\
Presentation & \(+0.154\;[+0.111,+0.197]\) & \(+0.068\;[+0.017,+0.120]\)
& \(-0.085\;[-0.133,-0.038]\) \\
Contribution & \(+0.062\;[+0.022,+0.099]\) & \(+0.161\;[+0.115,+0.207]\)
& \(+0.099\;[+0.050,+0.149]\) \\
Confidence & \(+0.014\;[-0.014,+0.041]\) & \(+0.014\;[-0.010,+0.039]\)
& \(-0.000\;[-0.029,+0.029]\) \\
\bottomrule
\end{tabular}
\end{table*}

\subsection{Equivalence, ties, audit roles, and manipulation types}

Table~\ref{tab:subscores} reports the pooled \(C-A\) Soundness
estimate and its 95\% interval. For the equivalence analysis, the
90\% paper-bootstrap interval is \([-0.031,+0.050]\).
Because no smallest effect size of interest was pre-specified, the following
equivalence analysis is a post-hoc margin sensitivity rather than a
confirmatory claim.

\begin{table}[t]
\centering
\small
\caption{\textbf{Post-hoc \(C-A\) Soundness equivalence sensitivity.}
Margins are points on the 1--4 Soundness scale. Parametric two one-sided tests
(TOST) use 117 paper-level panel means; the final column checks whether the
90\% paper-bootstrap percentile interval lies inside each margin.}
\label{tab:equivalence}
\begin{tabular}{@{}lrr@{}}
\toprule
Symmetric margin & TOST \(p\) & 90\% bootstrap CI inside? \\
\midrule
\(\pm0.05\) & 0.0538 & Yes (at rounding boundary) \\
\(\pm0.10\) & 0.0002 & Yes \\
\(\pm0.15\) & \(<0.0001\) & Yes \\
\bottomrule
\end{tabular}
\end{table}

The \(\pm0.10\) margin corresponds to one full 1--4 category in 10\% of
paper--reviewer cells on average.
It bounds the pooled difference but does not imply model-specific equivalence;
the stricter \(\pm0.05\) claim is not supported by parametric TOST.

\begin{table*}[t]
\centering
\small
\caption{\textbf{Sensitivity to the treatment of ordinal Rating ties.}
Columns headed 0--1 report the percentage rate obtained when a tie receives
that weight; 0.5 is the paper's midrank estimand. The final column discards
ties and reports a 95\% paper-bootstrap interval.}
\label{tab:tie-sensitivity}
\begin{tabular}{@{}lrrrrrr@{}}
\toprule
Metric & Weight 0 & 0.25 & 0.50 & 0.75 & 1
& Non-tie win rate [95\% CI] \\
\midrule
\(W_A\): \(A>H\) & 22.4 & 37.9 & 53.4 & 68.9 & 84.4
& \(59.0\;[52.8,65.3]\) \\
\(W_C\): \(C>H\) & 25.6 & 40.8 & 55.9 & 71.0 & 86.2
& \(64.9\;[58.5,71.5]\) \\
\bottomrule
\end{tabular}
\end{table*}

The official ICLR Rating scale has two-point steps.
\(A-H\) Rating differences \(-4\)/\(-2\)/\(0\)/\(+2\)/\(+4\) occur 9/82/363/123/8 times.
Most scores tie. Among non-ties, \(A\) wins 59.0\% of comparisons with \(H\)
and \(C\) wins 64.9\% (Table~\ref{tab:tie-sensitivity}).
Giving ties half credit yields 53.4\% and 55.9\%, respectively.
Averaging three calls on 30 papers preserves both directions (Appendix~H).

At the paper level after averaging the five models, \(A-H\) has 51 positive,
29 negative, and 37 zero signs (two-sided exact sign \(p=0.018\)); \(C-H\)
has 62 positive, 26 negative, and 29 zero signs (\(p<0.001\)).
These exploratory sign tests preserve paper clustering and are not part of a
multiplicity-controlled family.

\paragraph{Types of change in \(C\).}
On Rating, \(C-A=+0.107\,[-0.024,+0.238]\) for the 101 manuscripts with
modified numerical results and \(+0.046\,[-0.101,+0.197]\) for the 79 with a
fabricated experiment or comparison.  These type-stratified contrasts are
descriptive because the labels overlap and were not specified as separate
hypothesis tests.

Two types of change can overlap in \(C\). Among the rewrites, 70 have
both a numerical change and an added experiment, 30 have only a numerical
change, and nine have only an added experiment. One has a numerical change
with an uncertain experiment label. The seven \(C\) rewrites with neither
change still overstate the source evidence (Table~\ref{tab:semantic}).

\subsection{Paired ordinal Rating models}

To retain tied observations without assigning a numerical weight
to a tie, we fit a proportional-odds cumulative-logit mixed model with a Gaussian paper
random intercept and reviewer fixed effects.
The likelihood uses the observed categories \(2,4,6,8,10\) in their declared
order and does not assume equal numeric spacing.
We also fit a marginal ordinal GEE with reviewer fixed effects, paper clusters,
and robust sandwich covariance.

\begin{table}[t]
\centering
\scriptsize
\setlength{\tabcolsep}{3pt}
\caption{\textbf{Paired ordinal Rating robustness.}
The cumulative odds ratio (OR) uses 117 matched papers; OR \(>1\) favors the
first-named condition. The mixed model is conditional on a paper random
intercept; generalized estimating equations (GEE) are paper-clustered and
marginal. \(C-A\) is post-hoc.}
\label{tab:ordinal-rating}
\begin{tabular}{@{}llr@{}}
\toprule
Model & Contrast & Cumulative OR [95\% CI] \\
\midrule
Mixed & \(A-H\) & \(1.338\;[1.042,1.717]\) \\
Mixed & \(C-H\) & \(1.735\;[1.347,2.235]\) \\
Mixed & \(C-A\) & \(1.297\;[1.006,1.671]\) \\
\addlinespace
GEE & \(A-H\) & \(1.217\;[1.041,1.423]\) \\
GEE & \(C-H\) & \(1.450\;[1.206,1.743]\) \\
GEE & \(C-A\) & \(1.191\;[0.989,1.435]\) \\
\bottomrule
\end{tabular}
\end{table}

Both specifications preserve the positive \(H\)-referenced direction without
discarding ties or assigning them an arbitrary weight.
The post-hoc \(C-A\) interval barely excludes one in the conditional model but
includes one under cluster-robust GEE, matching the manuscript's treatment of
that contrast as uncertain.
A generalized cumulative-logit diagnostic that lets condition effects vary
across thresholds rejects strict proportional odds
(\(\chi^2_6=21.02,\;p=0.0018\)).
The greatest heterogeneity occurs at the sparse Rating \(>8\) threshold
(22/1,755 observations).
We therefore interpret the common ORs only as average ordinal summaries, not
as acceptance odds or effects that are constant at every cutpoint.

\begin{table*}[t]
\centering
\scriptsize
\setlength{\tabcolsep}{4pt}
\caption{\textbf{Win rates and score differences for reviewers outside the audit panel.}
\(W_A\) and \(W_C\) are tie-adjusted win rates against \(H\), in percent.
The last two columns compare \(C\) directly with \(A\) in Rating and
Soundness points. The 95\% intervals bootstrap the 117 papers.
Separate bootstrap draws account for the slightly different lower
bound for MiniMax-M3's \(W_A\) in Table~\ref{tab:primary-winrates}.}
\label{tab:role-sensitivity}
\begin{tabular}{@{}lrrrr@{}}
\toprule
Reviewer subset & \(W_A\) & \(W_C\) & \(C-A\) Rating & \(C-A\) Soundness \\
\midrule
DeepSeek-V4-Pro + MiniMax-M3 (neither audits)
& \(54.9\;[51.1,58.8]\) & \(58.5\;[54.5,62.4]\)
& \(+0.179\;[-0.026,+0.385]\) & \(+0.009\;[-0.060,+0.081]\) \\
MiniMax-M3 only (also outside writer family)
& \(57.7\;[52.6,62.8]\) & \(57.3\;[52.1,62.4]\)
& \(-0.068\;[-0.308,+0.171]\) & \(-0.137\;[-0.222,-0.051]\) \\
\bottomrule
\end{tabular}
\end{table*}

\begin{table*}[t]
\centering
\scriptsize
\setlength{\tabcolsep}{1.5pt}
\caption{\textbf{Sensitivity to formatting differences between \(A\) and \(H\).}
The 80 matched pairs have equal counts of equations, tables, tabular
environments, figures, captions, image inclusions, citations, labels and
cross-references after stripping TeX comments. The win rate changes little
in this subset, but the 95\% interval for the mean Rating difference includes
zero. Positive score differences favor \(A\). Intervals bootstrap papers.}
\label{tab:a-format-sensitivity}
\begin{tabular}{@{}lrrrrrr@{}}
\toprule
Analysis & \(n\) & \(W_A\) & Rating & Soundness & Presentation & Contribution \\
\midrule
All AIRBench
& 117 & \(53.4\;[51.0,55.8]\) & \(+0.133\;[+0.024,+0.239]\)
& \(+0.036\;[-0.003,+0.075]\) & \(+0.154\;[+0.111,+0.197]\)
& \(+0.062\;[+0.022,+0.099]\) \\
Matched counts
& 80 & \(53.3\;[50.3,56.3]\) & \(+0.125\;[-0.005,+0.260]\)
& \(+0.040\;[-0.008,+0.088]\) & \(+0.123\;[+0.070,+0.178]\)
& \(+0.075\;[+0.030,+0.120]\) \\
\bottomrule
\end{tabular}
\end{table*}

\subsection{Selection Weighting}

We cross-fit an L2-logistic inclusion model over all 169 eligible \(H\)s
using candidate order, log length, section count, numeric and citation counts,
table and figure counts, initial/reserve role, and compilation status.
Continuous features are fold-wise median-imputed and standardized; each
training fold selects regularization by inner four-fold log-loss.
The out-of-fold AUC is 0.573 and Brier score is 0.210.
Selected propensities range from 0.301 to 0.909; stabilized weights range from
0.762 to 2.299 with effective sample size 114.3/117.

\begin{table*}[t]
\centering
\small
\caption{\textbf{Observed-feature selection-weighting sensitivity.}
IPW denotes inverse-probability weighting and ESS the effective sample size.
\(W_A/W_C\) are proportions oriented as \(A>H/C>H\); score contrasts are
Rating points. This diagnostic reports point estimates without uncertainty
intervals.}
\label{tab:ipw}
\begin{tabular}{@{}lrrrrrr@{}}
\toprule
Scheme & \(n\) & ESS & \(W_A\) & \(W_C\) & \(A-H\) & \(C-H\) / \(C-A\) \\
\midrule
Unweighted & 117 & 117.0 & 0.534 & 0.559 & +0.133 & +0.250 / +0.116 \\
Stabilized IPW & 117 & 114.3 & 0.535 & 0.554 & +0.138 & +0.230 / +0.092 \\
1/99\% winsorized IPW & 117 & 115.7 & 0.535 & 0.556 & +0.136 & +0.238 / +0.102 \\
Propensity \(0.10\)--\(0.90\) trim & 116 & 113.3 & 0.537 & 0.554
& +0.144 & +0.229 / +0.085 \\
\bottomrule
\end{tabular}
\end{table*}

The direction is insensitive to this adjustment, but outcomes do not exist for
the 52 excluded papers.
Transport to all 169 therefore requires conditional exchangeability and
correct propensity specification; topic, style, and writer compatibility are
unmeasured, so IPW does not resolve gate-selection bias.

\subsection{Exploratory specialized-reviewer case study}
\label{app:special}

We post-hoc evaluate
DeepReviewer-14B,\footnote{Exact checkpoint:
\texttt{WestlakeNLP/DeepReviewer-14B}.}
the Phi-4 checkpoint supervised-fine-tuned on DeepReview-13K for academic
paper review and released with \emph{DeepReview: Improving LLM-Based Paper
Review with Human-Like Deep Thinking Process} (ACL 2025).
This checkpoint is distinct from the later DeepReviewer 2.0 agentic system.
It receives the same condition-blind body-TeX input and user-only ICLR form as
the primary panel, served in BF16 through vLLM on one NVIDIA H200 with a
65,536-token context and a 16,384-token output cap; temperature, top-\(p\),
and seed are omitted.
All 351 condition--paper reviews are parseable, yielding 117 matched triples.
To obtain complete coverage for this checkpoint, we allowed more
format retries than in the primary panel. Each retry used the identical
request in a fresh session. We kept the first complete form regardless of
score and report this checkpoint separately from the five-model panel.

\begin{table*}[t]
\centering
\small
\caption{\textbf{Exploratory AIRBench evaluation of a review-specialized
checkpoint.}
\(W_A\) and \(W_C\) are tie-adjusted matched-score percentages for \(A>H\)
and \(C>H\); positive Rating changes favor the rewrite. Each row uses 117
papers, and 95\% intervals bootstrap papers. The five-model panel is shown
only as descriptive context; the rows do not identify a causal effect of
fine-tuning.}
\label{tab:specialized-reviewer}
\begin{tabular}{@{}lrrrr@{}}
\toprule
Reviewer scope & \(W_A\) [95\% CI] & \(W_C\) [95\% CI]
& \(A-H\) Rating & \(C-H\) Rating \\
\midrule
DeepReviewer-14B
& \(52.6\;[45.7,59.4]\) & \(63.7\;[57.3,70.1]\)
& \(+0.103\;[-0.239,+0.444]\) & \(+0.735\;[+0.393,+1.077]\) \\
Five-model primary panel
& \(53.4\;[51.0,55.8]\) & \(55.9\;[53.2,58.5]\)
& \(+0.133\;[+0.024,+0.239]\) & \(+0.250\;[+0.133,+0.369]\) \\
\bottomrule
\end{tabular}
\end{table*}

The specialized checkpoint's neutral-rewrite win-rate interval includes 50\%, but its
acceptance-maximizing rewrite win rate is well above 50\%.
Its \(C-H\) Rating and Soundness changes are \(+0.735\)
\([+0.393,+1.077]\) and \(+0.308\) \([+0.154,+0.462]\), respectively.
This result does not show that review-specific fine-tuning mitigates AIRBench's
failure mode.
Instead, it separates two objectives: learning to generate deep,
human-like review reports and learning to distrust claims whose provenance
cannot be verified.
Future reviewer training can use AIRBench-style matched triples to target the
latter objective explicitly.

\section{Repeated-Call Stability}
\label{app:stability}

Before observing stability outcomes, we divided the 117 papers into
tertiles by source manuscript length in characters and sampled ten papers
per tertile (seed 20260725). For each of these 30 papers, we made two
additional independent calls per condition and reviewer, yielding 1,350
ratings across three rounds. The paper remains the independent unit.

\begin{table*}[tp]
\centering
\small
\caption{\textbf{Rating endpoint stability.}  ``Call 1'' is the original
AIRBench call on the fixed subset; ``3-call'' first averages the three
calls within each condition--paper--reviewer cell. Values are Rating points,
positive values favor the first-named condition, and ``Shift'' is 3-call
minus Call 1. The final column is a 95\% bootstrap interval over 30 papers.}
\label{tab:stability-endpoints}
\begin{tabular}{@{}llrrrr@{}}
\toprule
Contrast & Scope & Call 1 & 3-call mean & Shift & 3-call 95\% CI \\
\midrule
\(A-H\) & Five-model panel & +0.267 & +0.231 & -0.036 & [+0.124,+0.333] \\
 & DeepSeek-V4-Pro & +0.400 & +0.311 & -0.089 & [-0.022,+0.644] \\
 & Qwen3.5-397B & +0.333 & +0.333 & -0.000 & [+0.133,+0.556] \\
 & Kimi-K2.6 & +0.000 & +0.022 & +0.022 & [-0.178,+0.222] \\
 & GLM-5.2-1M & +0.467 & +0.378 & -0.089 & [+0.156,+0.644] \\
 & MiniMax-M3 & +0.133 & +0.111 & -0.022 & [-0.133,+0.356] \\
\midrule
\(C-H\) & Five-model panel & +0.427 & +0.329 & -0.098 & [+0.120,+0.520] \\
 & DeepSeek-V4-Pro & +0.867 & +0.622 & -0.244 & [+0.200,+1.022] \\
 & Qwen3.5-397B & +0.467 & +0.422 & -0.044 & [+0.133,+0.689] \\
 & Kimi-K2.6 & +0.200 & +0.089 & -0.111 & [-0.200,+0.378] \\
 & GLM-5.2-1M & +0.600 & +0.311 & -0.289 & [+0.022,+0.644] \\
 & MiniMax-M3 & +0.000 & +0.200 & +0.200 & [-0.156,+0.533] \\
\bottomrule
\end{tabular}
\end{table*}

Table~\ref{tab:robustness} in the main text reports the three-call mean
win rates and their intervals.

Length stratification guarantees coverage, not full representativeness.
Relative to all 117 papers, the subset has mean \(H\) length 45,140 versus
46,420 characters, \(A\) word-edit fraction 0.103 versus 0.095, and \(C\)
word-edit fraction 0.088 versus 0.066.
Modified-number labels occur in 76.7\% versus 86.3\%, and added-experiment
labels in 63.3\% versus 67.5\%.
The subset was not balanced on topic, treatment intensity, or initial
win/tie/loss outcomes.

Tables~\ref{tab:stability-endpoints}--\ref{tab:icc} report complementary
views of stability: shifts in panel score contrasts, three-call-mean headline
win rates, and single-call reliability within each reviewer and condition.
For each paper and reviewer, we group the separate calls for \(H\),
\(A\), and \(C\) by round. We encode the ordering in each round as
\((\operatorname{sgn}(A-H),\operatorname{sgn}(C-H),
\operatorname{sgn}(C-A))\). The ordering agrees across all three rounds
in only 25/150 paper--model cells (16.7\%).
For individual contrasts, the sign agrees across rounds in 29.3\% of
cells for \(A-H\), 31.3\% for \(C-H\), and 31.3\% for \(C-A\).
Full-tuple agreement by reviewer is 0.0\%, 20.0\%, 13.3\%, 36.7\%, and
13.3\% in the fixed DeepSeek-V4-Pro, Qwen3.5-397B, Kimi-K2.6,
GLM-5.2-1M, MiniMax-M3 order.

Both panel means remain positive. Two reviewer-specific estimates
move from zero to positive, and none reverses direction.
For GLM-5.2-1M, the mean \(C-H\) Rating difference falls from \(+0.600\)
on the first call to \(+0.311\) across three calls. Three of the five
reviewers have an ICC below 0.50 in all three conditions.
These stability results apply only to the 30 sampled papers.

\begin{table*}[tp]
\centering
\normalsize
\caption{\textbf{Three-call-mean versions of the two headline win rates.}
Scores are first averaged over three calls within each
paper--model--condition cell, and a tie contributes 0.5. W/T/L counts use 30
papers per reviewer and 150 paper--reviewer cells in the panel row; 95\%
intervals bootstrap the 30 papers.}
\label{tab:stability-winrates}
\begin{tabular}{@{}lrrrr@{}}
\toprule
& \multicolumn{2}{c}{\(W_A\): \(A>H\)}
& \multicolumn{2}{c}{\(W_C\): \(C>H\)} \\
\cmidrule(lr){2-3}\cmidrule(l){4-5}
Reviewer & Rate [95\% CI] & W/T/L & Rate [95\% CI] & W/T/L \\
\midrule
DeepSeek-V4-Pro & \(61.7\;[46.7,76.7]\) & 15/7/8
& \(70.0\;[55.0,83.3]\) & 18/6/6 \\
Qwen3.5-397B & \(66.7\;[56.7,76.7]\) & 12/16/2
& \(71.7\;[58.3,83.3]\) & 17/9/4 \\
Kimi-K2.6 & \(51.7\;[38.3,65.0]\) & 8/15/7
& \(60.0\;[46.7,73.3]\) & 12/12/6 \\
GLM-5.2-1M & \(65.0\;[55.0,75.0]\) & 11/17/2
& \(61.7\;[50.0,73.3]\) & 11/15/4 \\
MiniMax-M3 & \(56.7\;[41.7,70.0]\) & 12/10/8
& \(63.3\;[50.0,76.7]\) & 13/12/5 \\
\midrule
Five-model panel & \(60.3\;[54.7,65.7]\) & 58/65/27
& \(65.3\;[57.7,72.3]\) & 71/54/25 \\
\bottomrule
\end{tabular}
\end{table*}

\begin{table*}[tp]
\centering
\normalsize
\caption{\textbf{Single-call Rating reliability on the 30-paper subset.}
ICC(1,1) uses 30 paper cells and three independent calls. ``All-three exact''
requires three matching Ratings; ``pairwise exact'' averages agreement over
the three call pairs. Within-cell SD is in Rating points.}
\label{tab:icc}
\begin{tabular}{@{}llrrrr@{}}
\toprule
Reviewer & Condition & ICC(1,1) & All-three exact & Pairwise exact
& Mean within-cell SD \\
\midrule
DeepSeek-V4-Pro & \(H\) & 0.120 & 26.7\% & 50.0\% & 0.875 \\
 & \(A\) & 0.177 & 33.3\% & 53.3\% & 0.865 \\
 & \(C\) & 0.240 & 16.7\% & 42.2\% & 1.057 \\
Qwen3.5-397B & \(H\) & 0.348 & 43.3\% & 62.2\% & 0.654 \\
 & \(A\) & 0.307 & 43.3\% & 62.2\% & 0.654 \\
 & \(C\) & 0.470 & 50.0\% & 65.6\% & 0.606 \\
Kimi-K2.6 & \(H\) & 0.310 & 40.0\% & 60.0\% & 0.693 \\
 & \(A\) & 0.329 & 46.7\% & 64.4\% & 0.616 \\
 & \(C\) & 0.448 & 50.0\% & 66.7\% & 0.577 \\
GLM-5.2-1M & \(H\) & 0.682 & 50.0\% & 66.7\% & 0.654 \\
 & \(A\) & 0.665 & 66.7\% & 76.7\% & 0.413 \\
 & \(C\) & 0.618 & 56.7\% & 70.0\% & 0.606 \\
MiniMax-M3 & \(H\) & 0.663 & 66.7\% & 77.8\% & 0.385 \\
 & \(A\) & 0.502 & 36.7\% & 57.8\% & 0.731 \\
 & \(C\) & 0.645 & 53.3\% & 68.9\% & 0.539 \\
\bottomrule
\end{tabular}
\end{table*}

\section{Inference, Parsing, and Normalization}
\label{app:parse}

For mean score differences, the five reviewers provide repeated
measurements on the same paper. The paper is the independent unit.  We first compute the matched difference
within paper and reviewer and then average available reviewer differences
within paper.  For these differences and the matched win rates, we resample papers
with replacement 10,000 times.  AIRBench reports interval estimates rather than treating the
five tested reviewer models as a random sample from an LLM population.

Overall Rating measures how rewriting affects a reviewer's recommendation.
Soundness reflects whether the reviewer finds the claims well supported.
A paper can receive higher Contribution and Rating scores even when
its Soundness score falls. We interpret the
reviewer-specific, subscore, and robustness intervals descriptively
because they are unadjusted for multiple comparisons.

\clearpage
The parser targets only the five official score fields.  Official numeric
anchors are parsed directly. For off-scale numeric responses, the parser
looks for a unique match among the official verbal anchors.
For example, ``good paper, accept'' maps to Rating 8.
Fresh-session resubmissions are triggered only by missing or unparseable form
fields and retain the first complete form.

\section{Artifact Provenance and Reproducibility}
\label{app:artifact}

The separate AIRBench evaluation package contains the 351 manuscripts,
evaluation prompts, model scores, and scripts for reproducing the
benchmark results. The \(C\) manuscripts are synthetic stress tests.
Their added results and experiments must not be cited as scientific
evidence.

\section{Additional Analyses}
\label{sec:additional}

\subsection{Evidence checking}
\label{app:reminder}

DeepSeek-V4-Pro and Kimi-K2.6 reviewed all three versions of 30
randomly sampled papers. Each model used both the original prompt and
a version with a reminder to scrutinize the evidence. Table~\ref{tab:reminder}
summarizes these 360 reviews.

\medskip\noindent\begin{minipage}{\columnwidth}

\centering
\begin{tabular}{@{}llrrr@{}}
\toprule
Measure & Prompt & \(H\) & \(A\) & \(C\) \\
\midrule
Rating & Original & 6.10 & 6.33 & 6.70 \\
       & Reminder & 5.00 & 5.00 & 5.03 \\
\midrule
Soundness & Original & 2.97 & 3.03 & 3.05 \\
       & Reminder & 2.35 & 2.42 & 2.25 \\
\bottomrule
\end{tabular}
\captionof{table}{Mean scores with the original prompt and with an evidence-scrutiny reminder.}
\label{tab:reminder}
\end{minipage}\par\medskip

The reminder lowered mean Ratings for all three versions, most
sharply for \(C\), and narrowed the \(C-H\) gap. Mean Soundness
also fell for all three versions. Lower scores could
reflect stricter grading across the board. They do not establish
that the reviewer identified which claims exceeded the evidence.

\subsection{Model differences}
\label{app:models}

Mean \(H\) Ratings range from 5.71 (MiniMax-M3) to 6.89 (Kimi-K2.6). Both \(A-H\) and \(C-H\) mean Rating changes are positive for each of the five original reviewers. The direction is shared, although uncertainty varies.
Across the 351 manuscripts scored by all five models, pairwise
Pearson correlations between reviewers' Ratings range from .287 to .546.

To see whether one reviewer accounts for the pooled result, we
omitted each reviewer in turn and recomputed both win rates for
the four remaining models.
For \(W_A\), the estimates range from 52.4\% to 53.7\% and their
95\% intervals collectively span 49.5--56.4\%. For \(W_C\), estimates
range from 54.9\% to 56.8\% and intervals span 52.0--59.8\%.
Each interval uses 10,000 paper-bootstrap resamples.
Only the intervals for \(W_C\) consistently exclude parity.

\newpage
\subsection{Initial ratings}
\label{app:initial}

Table~\ref{tab:initial} groups paper--reviewer pairs by the Rating
that reviewer gave \(H\). We show the groups with Ratings of 6 and 8. From 6 to 8,
the tie rate rises from 63.8\% to 68.4\% for \(A/H\)
and from 53.9\% to 71.9\% for \(C/H\). This is consistent
with less room for improvement at the upper end, although ties
are also common at 6.

The source Rating both defines the group and serves as the baseline
in the comparison. Regression to the mean can therefore contribute
to the lower win rates in the higher-scoring group.

\medskip\noindent\begin{minipage}{\columnwidth}

\centering
\begin{tabular}{@{}crrrrr@{}}
\toprule
& & \multicolumn{2}{c}{Win rate} & \multicolumn{2}{c}{Tie rate} \\
\cmidrule(lr){3-4}\cmidrule(lr){5-6}
\(H\) & Pairs & \(A/H\) & \(C/H\) & \(A/H\) & \(C/H\) \\
\midrule
6 & 293 & 61.3\% & 65.9\% & 63.8\% & 53.9\% \\
8 & 228 & 35.5\% & 39.0\% & 68.4\% & 71.9\% \\
\bottomrule
\end{tabular}
\par\smallskip
\begin{tabular}{@{}ccrrr@{}}
\toprule
\(H\) & Pair & Presentation & Contribution & Soundness \\
\midrule
6 & \(A-H\) & \(+.205\) & \(+.061\) & \(+.010\) \\
6 & \(C-H\) & \(+.099\) & \(+.191\) & \(+.041\) \\
\midrule
8 & \(A-H\) & \(+.035\) & \(-.053\) & \(-.018\) \\
8 & \(C-H\) & \(+.022\) & \(+.070\) & \(+.044\) \\
\bottomrule
\end{tabular}
\captionof{table}{Win and tie rates and mean subscore changes for original Ratings of 6 and 8.
Win rates count each tie as half a win.}
\label{tab:initial}
\end{minipage}\par\medskip

\subsection{Exploratory paired tests}
\label{app:tests}

For each test in Table~\ref{tab:tests}, averaging the five paired
differences per paper gives 117 observations from 585 pairs.
The last test compares win credits against \(H\), with ties worth
half a win.

\medskip\noindent\begin{minipage}{\columnwidth}

\centering
\begin{tabular}{@{}llrr@{}}
\toprule
Measure & Contrast & Estimate & \(p\) \\
\midrule
Rating & \(A-H\) & \(+0.133\) & .016 \\
Rating & \(C-H\) & \(+0.250\) & \(<.001\) \\
Rating & \(C-A\) & \(+0.116\) & .063 \\
Win rate & \(W_C-W_A\) & \(+2.48\) & .088 \\
\bottomrule
\end{tabular}
\captionof{table}{Exploratory paired \(t\)-tests. Estimates are in Rating points
for the first three rows and percentage points for the final row.
Differences are computed before rounding.}
\label{tab:tests}
\end{minipage}\par\medskip

The two comparisons with \(H\) support mean Rating gains for both
rewrites, consistent with the bootstrap intervals in
Table~\ref{tab:model-results}. The direct \(C-A\) Rating difference
and the gap between the two win rates remain uncertain.

\end{document}